\ifdefined\pdfminorversion\pdfminorversion=7\relax\fi
\ifdefined\pdfinfoomitdate\pdfinfoomitdate=1\relax\fi
\ifdefined\pdfsuppressptexinfo\pdfsuppressptexinfo=-1\relax\fi
\ifdefined\pdftrailerid\pdftrailerid{}\fi
\documentclass[10pt,twocolumn,letterpaper]{article}

\usepackage[pagenumbers]{cvpr} 

\DeclareMathSizes{6.5}{6}{5}{5}
\DeclareMathSizes{7.6}{8}{5}{5}

\definecolor{cvprblue}{rgb}{0.21,0.49,0.74}
\usepackage[breaklinks,colorlinks,allcolors=cvprblue]{hyperref}

\title{ISCMark: Semantic-Guided Watermarking for Proactive Deepfake Forensics in Image Semantic Communication}

\author{
    Chunzhou Tu$^{1}$, Dan Ma$^{1}$, Jiyou Chen$^{2}$, Zhiqing Guo$^{1}$\thanks{Corresponding author.}\\
    $^{1}$School of Computer Science and Technology, Xinjiang University, Urumqi, China\\
    $^{2}$College of Computer Science and Technology, Hengyang Normal University, Hengyang, China
}

\begin{document}
\maketitle
\begin{abstract}
Image semantic communication (ISC) enables efficient and robust visual information transmission and holds promise as an important communication paradigm for future sixth-generation (6G) networks. However, existing proactive forensic methods remain focused on conventional image transmission scenarios, limiting their applicability to ISC. To bridge this gap, we propose ISCMark, the first end-to-end semantic-guided watermarking framework for proactive deepfake forensics in ISC. Specifically, we design an Adversarial Semantic Reconstruction (ASR) mechanism that employs reconstruction surrogates to simulate ISC transmission. ASR guides the encoder to embed the watermark in semantically relevant features, improving watermark resistance to semantic transmission distortions. Moreover, we formulate a Forensic Recovery Constraint (FRC) mechanism to enhance watermark robustness against deepfake manipulation after ISC transmission. To support end-to-end training, we develop a Selective Gradient Propagation (SGP) strategy that approximates the Jacobians of the surrogate reconstruction at early steps as identity matrices, thereby reducing backpropagation cost. Experiments across four ISC systems and four deepfake techniques show that ISCMark is more robust than state-of-the-art forensic methods against semantic transmission distortions and subsequent deepfake manipulation while preserving visual imperceptibility, suggesting its promise for proactive forensics in future ISC-enabled networks.
\end{abstract}

\begin{figure}[t]
  \centering
  \includegraphics[width=\columnwidth]{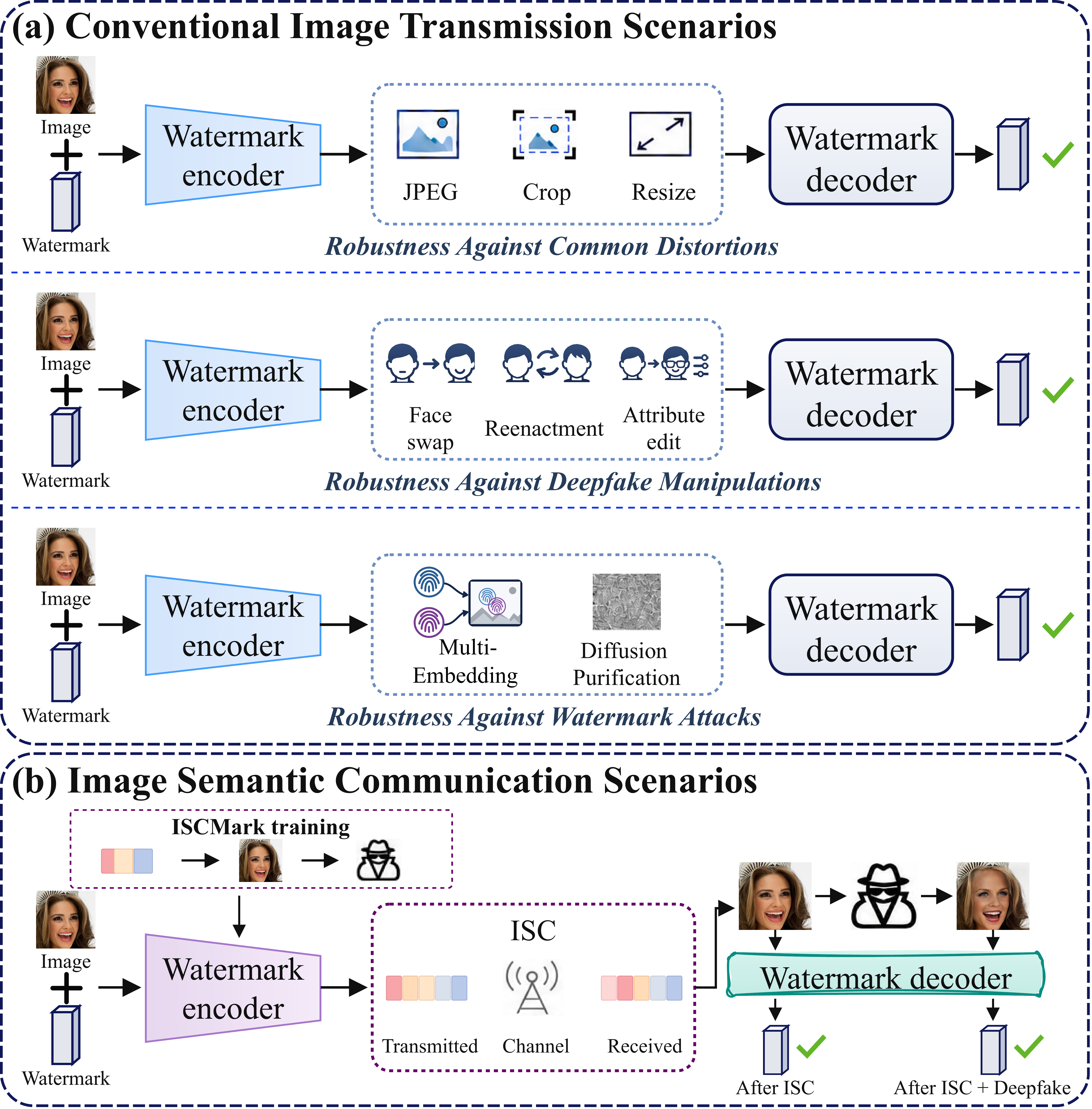}
  \caption{Comparison of proactive forensic paradigms. (a) Existing methods are effective against common distortions, deepfake manipulations, and watermark attacks in conventional image transmission scenarios, yet their robustness under ISC remains unexplored. (b) We extend the proactive deepfake forensics to ISC scene for the first time, which effectively improves the robustness of the watermark to semantic transmission distortion and subsequent deepfake manipulation.}
  \label{fig:overview}
\end{figure}

\section{Introduction}

Image semantic communication (ISC) has emerged as a promising communication paradigm for future sixth-generation (6G) networks~\cite{qin2022semantic,zhang2024advances}. ISC extracts compact semantic representations from images and transmits them to the receiver for reconstruction, thereby reducing transmission overhead while preserving perceptual quality~\cite{yang2023witt,yang2025swinjscc}. However, in the pursuit of efficient and reliable transmission, the authenticity of images transmitted through ISC must not be overlooked. Deepfake techniques can manipulate facial images by swapping identities or altering expressions, producing visually convincing forgeries~\cite{rossler2019faceforensics,wang2025reliability}. These forgeries may mislead users or even facilitate identity impersonation. Therefore, verifying image provenance and authenticity is essential to ensure trustworthy visual communication in ISC.

Proactive forensics provides an effective means of tracing image provenance by embedding imperceptible digital watermarks before release~\cite{wang2021faketagger,wu2023sepmark,wu2024advmark}. However, digital watermarks are susceptible to damage from various image processing operations. Thus, early deep watermarking studies primarily focused on improving watermark robustness against common distortions such as compression and cropping~\cite{zhu2018hidden,jia2021mbrs}. Subsequent studies introduced deep watermarking into proactive deepfake forensics, maintaining robustness to common distortions while ensuring watermark recoverability under malicious deepfake manipulations such as face swapping and attribute editing, thereby enabling reliable provenance tracing after manipulations~\cite{wang2021faketagger,wu2023sepmark,wu2024advmark}. Moreover, to counter emerging attacks targeting the watermark, such as regeneration-based watermark removal~\cite{guo2024freqmark} and multi-embedding attacks~\cite{jia2026mea}, recent studies have further enhanced watermark resistance to these threats. As illustrated in Fig.~\ref{fig:overview}, existing methods have demonstrated strong robustness against these distortions and attacks in conventional image transmission scenarios. However, as image transmission shifts toward ISC, whether their embedded watermarks can still be reliably recovered after transmission to support provenance tracing remains unexplored.

Unlike conventional image transmission that prioritizes pixel-level fidelity, ISC prioritizes transmitting task-relevant semantic representations, allowing the receiver to reconstruct images semantically consistent with the original~\cite{qin2022semantic,zhang2024advances}. In fact, digital watermarks typically take the form of visually imperceptible signals that are not relevant to the communication task. This mismatch may cause part of the watermark to be discarded during semantic extraction and compression, and image reconstruction at the receiver may further alter features associated with the watermark. Thus, while facial identity and visual quality are preserved, the high-frequency details carrying the watermark are inevitably degraded. To examine this impact, we evaluate several representative proactive forensic methods and show that their watermark decoding performance drops markedly after ISC transmission and deteriorates further following deepfake manipulation.

Based on the above analysis, proactive forensics in ISC must account for the effects of both semantic transmission distortions and subsequent deepfake manipulation on the watermark. To this end, we design an Adversarial Semantic Reconstruction (ASR) mechanism that employs reconstruction surrogates to simulate semantic information extraction, transmission, and image reconstruction across different ISC systems, thereby modeling their impact on the watermark. By applying watermark recovery supervision to the surrogate reconstructions, ASR guides the encoder to embed the watermark in semantically relevant features, improving robustness against semantic transmission distortions. Moreover, considering that reconstructed images also undergo deepfake manipulation after ISC transmission, we formulate a Forensic Recovery Constraint (FRC) mechanism to enhance watermark robustness against it. However, end-to-end training becomes computationally expensive if the entire multi-step surrogate reconstruction process is incorporated. To address this, we develop a Selective Gradient Propagation (SGP) strategy that approximates the Jacobians of the surrogate reconstruction at early steps as identity matrices, thereby reducing the backpropagation cost. Our main contributions are as follows:

\begin{itemize}
  \item To the best of our knowledge, this is the first work to propose a proactive deepfake forensics framework for ISC, revealing the vulnerability of existing forensic watermarks under semantic transmission.
  \item We propose ISCMark, an end-to-end semantic-guided watermarking framework for ISC. We jointly design ASR and FRC to enhance watermark robustness against ISC transmission and subsequent deepfake manipulation, and develop the SGP strategy to reduce the backpropagation cost, enabling end-to-end optimization.
  \item We conduct extensive experiments across four ISC systems, four deepfake manipulation methods, and multiple image resolutions, demonstrating that ISCMark achieves superior robustness over state-of-the-art forensic methods against semantic transmission distortions and subsequent deepfake manipulation while preserving visual imperceptibility.
\end{itemize}

\section{Related Work}
\label{sec:related}

\subsection{Robust Watermarking for Deepfake Forensics}

Robust image watermarking has been widely used for copyright protection and source tracing. Zhu et al.~\cite{zhu2018hidden} jointly trained a watermark encoder and decoder with a differentiable noise layer to improve robustness to compression and cropping, while Jia et al.~\cite{jia2021mbrs} combined real and simulated JPEG compression during training. Guo et al.~\cite{guo2024freqmark} embedded watermarks by optimizing perturbations in the frequency domain of image latent representations to resist regeneration-based removal attacks. Lu et al.~\cite{lu2025vine} used blurring distortions as surrogate attacks and adapted a pretrained diffusion model as the watermark encoder to improve robustness to generative editing. Hu et al.~\cite{hu2024robustwide} further improved watermark robustness against instruction-driven image editing. However, these traditional watermarking technologies cannot effectively resist facial deepfake.

To address deepfake manipulations such as face swapping and expression reenactment, proactive forensic methods based on watermarking embed forensic information into images before publication and use watermark recovery and verification to support tasks such as detection, localization, and source tracing. Wang et al.~\cite{wang2021faketagger} added redundancy through channel coding and used a deepfake simulator during training to improve identifier recovery after manipulation. Wu et al.~\cite{wu2023sepmark} embedded a single watermark and employed robust and semi-robust decoders for source tracing and deepfake detection, respectively. He et al.~\cite{he2026waveguard} embedded watermarks in high-frequency subbands of the dual-tree complex wavelet transform and selected different subband combinations for robust and semi-robust decoding. Wu et al.~\cite{wu2026lidmark} jointly encoded facial landmarks and source identifiers, used landmark consistency checks for deepfake detection and tampering localization, and recovered the identifiers for source tracing. Jia et al.~\cite{jia2026mea} demonstrated that additional watermark embedding could corrupt existing forensic watermarks and cause source tracing to fail. Although these studies addressed common post-processing operations and malicious attacks in conventional image transmission, they did not explicitly consider the effect of ISC transmission on the watermark.

\subsection{Digital Watermarking in ISC}

Existing studies explored watermarking in ISC for semantic information protection and system ownership verification. Zuo et al.~\cite{zuo2024semantic} selected semantically important image points as embedding locations and embedded watermark information into their corresponding position vectors. Huo and Xiang~\cite{huo2026drsw} embedded watermarks in the discrete cosine transform domain of extracted semantic representations and jointly trained the watermarking modules with the ISC system. Their dual-stage framework enabled watermark recovery from both transmitted semantic representations and reconstructed images for copyright protection. Yang et al.~\cite{yang2025watcom} used poisoning-based training to implant a stealthy backdoor into shared semantic knowledge, with the verification mechanism activated only by an owner-exclusive implicit trigger. Han et al.~\cite{han2026ownership} embedded a fixed ownership watermark into every image to be transmitted, jointly trained the semantic codec and watermark decoder, and recovered the watermark from channel decoder output features to verify ISC system ownership.

However, these methods integrating watermarking into ISC systems primarily serve semantic information protection or system ownership verification, but typically rely on joint training or system modifications. This limits their direct applicability to proactive deepfake forensics. On the one hand, proactive deepfake forensics embeds watermarks on the sender side before content release, whereas deployed ISC systems typically cannot be jointly trained or modified. On the other hand, these methods are not designed to withstand deepfake manipulation after transmission. To bridge this gap, we propose ISCMark, a proactive deepfake forensic framework. It operates without modifying or retraining existing ISC systems, and significantly improves watermark recoverability against both semantic transmission and subsequent deepfake manipulation, offering a practical solution for future ISC-enabled networks.

\section{Methodology}
\begin{figure*}[t]
  \centering
  \includegraphics[width=0.98\textwidth]{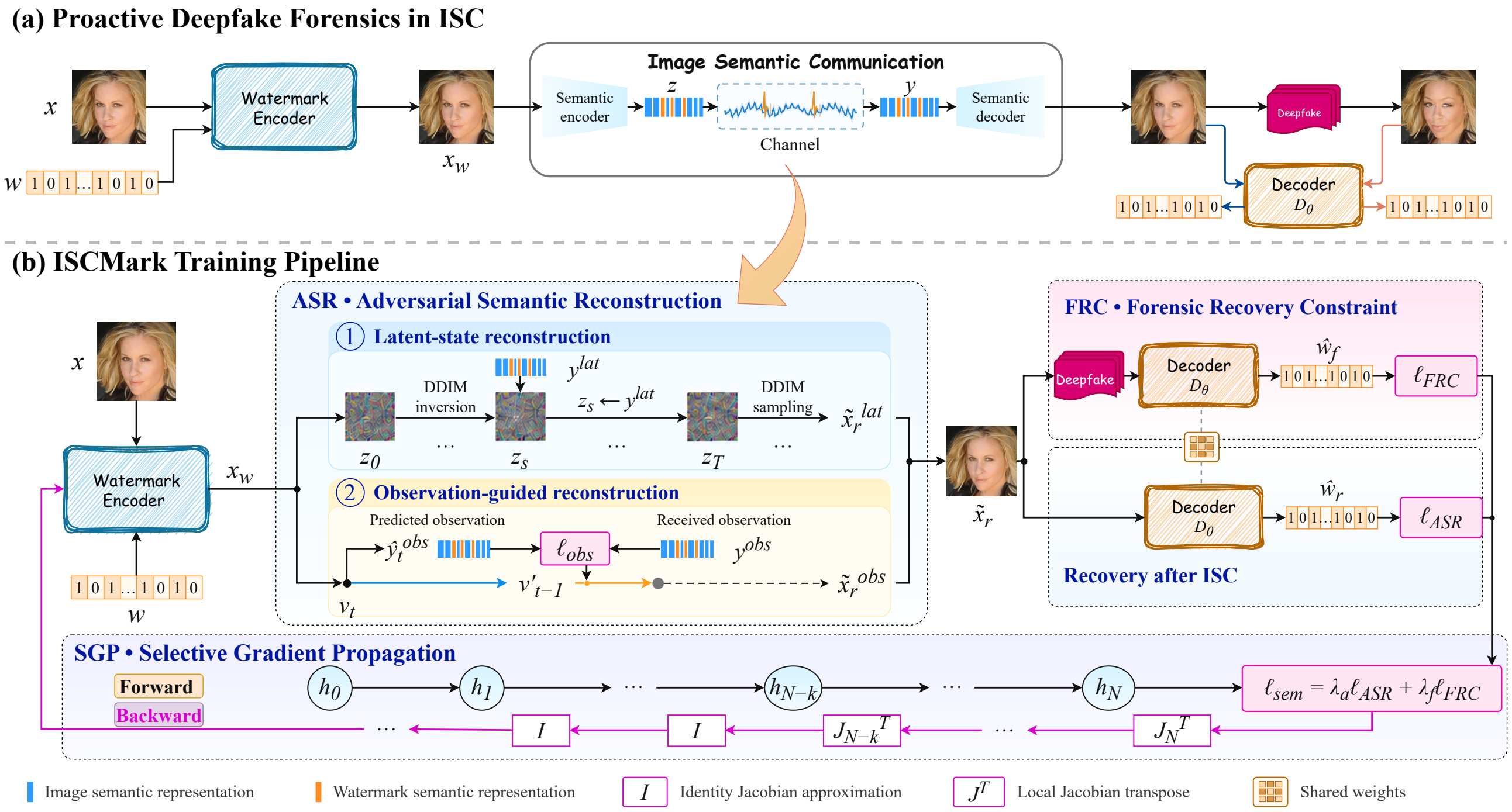}
  \caption{Overview of ISCMark. (a) For proactive deepfake forensics in ISC, we embed watermark $\mathbf{w}$ into image $\mathbf{x}$ to produce $\mathbf{x}_{w}$, enabling watermark recovery after ISC transmission and subsequent deepfake manipulation. (b) During training, we pass $\mathbf{x}_{w}$ through the ASR mechanism (latent-state and observation-guided reconstruction surrogates) to obtain $\widetilde{\mathbf{x}}_{r}$. We use a shared decoder $D_{\theta}$ to recover $\widehat{\mathbf{w}}_{r}$ and $\widehat{\mathbf{w}}_{f}$ before and after deepfake manipulation, yielding losses $\ell_{\mathrm{ASR}}$ and $\ell_{\mathrm{FRC}}$. Finally, we adopt the SGP strategy to propagate gradients of the combined loss $\ell_{\mathrm{sem}}$ through the surrogates for end-to-end optimization.}
  \label{fig:framework}
\end{figure*}

As illustrated in Fig.~\ref{fig:framework}, we train ISCMark for watermark recovery after ISC transmission and subsequent deepfake manipulation. We model semantic information extraction, semantic transmission, and image reconstruction with frozen reconstruction surrogates in the ASR mechanism. We enforce watermark recovery after subsequent deepfake manipulation with the FRC mechanism and enable end-to-end learning with the SGP strategy.

\subsection{Problem Formulation}
\label{sec:problem}

Given a face image $\mathbf{x} \in \mathbb{R}^{H \times W \times 3}$ and an $L$-bit watermark message $\mathbf{w} \in \{0, 1\}^L$ used for source tracing, we use the watermark encoder $E$ to embed $\mathbf{w}$ into $\mathbf{x}$ before image release.

\begin{equation}
  \mathbf{x}_{w}
  =
  E(\mathbf{x},\mathbf{w}).
  \label{eq:watermark_embedding}
\end{equation}

Here, $\mathbf{x}_w$ denotes the watermarked image, and $\mathbf{w}$ is randomly sampled from $\{0, 1\}^L$ during training. After image release, $\mathbf{x}_w$ may undergo ISC transmission followed by deepfake manipulation. Let $\mathrm{SC}(\cdot)$ denote the end-to-end ISC system, $\mathcal{M}(\cdot)$ a deepfake manipulation operator, and $D(\cdot)$ the watermark decoder with parameters $\theta$, denoted by $D_\theta$ in Fig.~\ref{fig:framework}.

\begin{equation}
  \begin{aligned}
    \mathbf{x}_{r}
    &=
    \mathrm{SC}(\mathbf{x}_{w}),
    &
    \widehat{\mathbf{w}}_{r}
    &=
    D(\mathbf{x}_{r}),
    \\
    \mathbf{x}_{f}
    &=
    \mathcal{M}(\mathbf{x}_{r}),
    &
    \widehat{\mathbf{w}}_{f}
    &=
    D(\mathbf{x}_{f}).
  \end{aligned}
  \label{eq:transmission_and_recovery}
\end{equation}

In Eq.~\eqref{eq:transmission_and_recovery}, $\mathbf{x}_r$ and $\mathbf{x}_f$ denote the reconstructed and manipulated images, and $\widehat{\mathbf{w}}_r$ and $\widehat{\mathbf{w}}_f$ are their recovered messages. At test time, $\mathbf{x}_w$ passes through an external ISC system, whereas during training we use frozen reconstruction surrogates to provide recovery supervision while optimizing the watermark encoder and decoder. Specifically, we use the ASR and FRC mechanisms to supervise watermark recovery after simulated ISC transmission and subsequent manipulation, respectively, since recovery after ISC alone does not guarantee recovery after subsequent manipulation.

\subsection{Adversarial Semantic Reconstruction}
\label{sec:asr}

We formulate the Adversarial Semantic Reconstruction (ASR) mechanism using frozen reconstruction surrogates to model the joint effects of semantic information extraction, semantic transmission, and image reconstruction during watermark training. We treat this process as an adversarial transformation that can degrade watermark recoverability, and optimize the watermark encoder and decoder using the post-reconstruction watermark recovery loss.

Recent studies have established neural joint source-channel coding as a foundation for image semantic communication~\cite{yang2023witt,yang2025swinjscc,zhang2024advances} and explored diffusion-based generative reconstruction for semantic image communication~\cite{tang2025trainingfree,wang2025diffcom}. Motivated by these developments, we use pretrained diffusion models to simulate the image semantic communication process during watermark training. The diffusion models remain frozen throughout this simulation. Existing diffusion-based ISC studies have explored recovering images by denoising received features~\cite{wu2024cddm,zhang2026sgdjscc,tang2025trainingfree} and guiding image reconstruction with received information~\cite{chen2024commin,wang2025diffcom,chen2025casc,grassucci2026gesco}. To simulate these two reconstruction processes during watermark training, we design Latent-State Reconstruction (LSR) and Observation-Guided Reconstruction (OGR), respectively.

At each training iteration, we sample $\xi \in \{\mathrm{lat}, \mathrm{obs}\}$ and apply the corresponding operator $\mathcal{R}_\xi$ to the watermarked image:

\begin{equation}
  \widetilde{\mathbf{x}}_{r}
  =
  \mathcal{R}_{\xi}(\mathbf{x}_{w}),
  \qquad
  \mathcal{L}_{\mathrm{ASR}}
  =
  \frac{1}{L}
  \left\|
  D(\widetilde{\mathbf{x}}_{r})-\mathbf{w}
  \right\|_{2}^{2}.
  \label{eq:asr_loss}
\end{equation}

By supervising watermark recovery on the reconstructed outputs, we encourage the encoder to embed the watermark in semantically relevant image features that remain available after semantic information extraction and image reconstruction.

\textbf{Latent-State Reconstruction.} In the LSR surrogate, we encode $\mathbf{x}_w$ into VAE latents~\cite{rombach2022latent} and apply the transmitter-side segment of DDIM inversion~\cite{song2021ddim}. A latent transmission layer power-normalizes the resulting tensor, packs it into complex symbols, and applies a simulated channel. The received symbols are unpacked into $\mathbf{y}^{\mathrm{lat}}$. At the receiver, we interpret this received latent representation as the intermediate diffusion state at step $\tau$, denoted by $\widehat{\mathbf{z}}_\tau$, which corresponds to $\mathbf{z}_s$ in Fig.~\ref{fig:framework}. The remaining DDIM inversion and sampling steps, denoted by $\Phi_{\mathrm{DDIM}}$, are then applied, followed by VAE decoding $\mathcal{D}_{\mathrm{VAE}}(\cdot)$. The reconstruction is given by:

\begin{equation}
  \begin{aligned}
    \widehat{\mathbf{z}}_{\tau} &= \mathbf{y}^{\mathrm{lat}},
    \qquad
    \widetilde{\mathbf{z}}_{0}
    =
    \Phi_{\mathrm{DDIM}}
    \!\left(\widehat{\mathbf{z}}_{\tau}\right),
    \\
    \widetilde{\mathbf{x}}_{r}^{\mathrm{lat}}
    &=
    \mathcal{D}_{\mathrm{VAE}}
    \!\left(\widetilde{\mathbf{z}}_{0}\right).
  \end{aligned}
  \label{eq:latent_reconstruction}
\end{equation}

\textbf{Observation-Guided Reconstruction.} In the OGR surrogate, we use a frozen pretrained Attention-based Deep JSCC (ADJSCC) model~\cite{xu2022adjscc} to map $\mathbf{x}_w$ to channel symbols and simulate a channel to obtain the received observation $\mathbf{y}^{\mathrm{obs}}$. Its frozen decoder then produces the reference reconstruction $\mathbf{x}_{0|y}$. We initialize the diffusion state by adding Gaussian noise to this reference reconstruction according to the diffusion noise schedule. At step $t$, the current state $\mathbf{v}_t$ yields a clean-image estimate $\widehat{\mathbf{x}}_0^{(t)}$. We pass this estimate through the same deterministic ADJSCC encoder without adding new channel noise to obtain the predicted observation $\widehat{\mathbf{y}}_t^{\mathrm{obs}}$. We then use the corresponding frozen decoder to obtain $\mathbf{x}_{0|\widehat{y}_t}$ and define

\begin{equation}
  \begin{aligned}
    \mathcal{L}_{\mathrm{obs}}^{(t)}
    ={}&
    \zeta
    \left\|
    \widehat{\mathbf{y}}_{t}^{\mathrm{obs}}
    -
    \mathbf{y}^{\mathrm{obs}}
    \right\|_{2}
    +
    \gamma
    \left\|
    \mathbf{x}_{0|\widehat{y}_{t}}
    -
    \mathbf{x}_{0|y}
    \right\|_{2},
    \\
    \mathbf{v}_{t-1}
    ={}&
    \mathbf{v}_{t-1}^{\prime}
    -
    \eta\,
    \operatorname{sg}
    \!\left(
      \nabla_{\mathbf{v}_{t}}
      \mathcal{L}_{\mathrm{obs}}^{(t)}
    \right),
  \end{aligned}
  \label{eq:observation_guidance}
\end{equation}

where $\mathbf{v}'_{t-1}$ denotes the diffusion update before observation guidance, $\eta$ is the guidance step size, and $\mathrm{sg}(\cdot)$ denotes stop-gradient. The first term measures consistency in the received observation, and the second term measures consistency in the corresponding reconstruction. We apply stop-gradient to the guidance derivative to avoid computing second-order derivatives of the guidance loss, while first-order supervision to $\mathbf{x}_w$ propagates from the received-observation initialization $\mathbf{x}_{0|y}$ through the denoising trajectory and the SGP strategy. Repeating these guided updates yields the reconstructed image $\widetilde{\mathbf{x}}_r^{\mathrm{obs}}$.

\begin{figure}[t]
  \centering
  \includegraphics[width=\columnwidth]{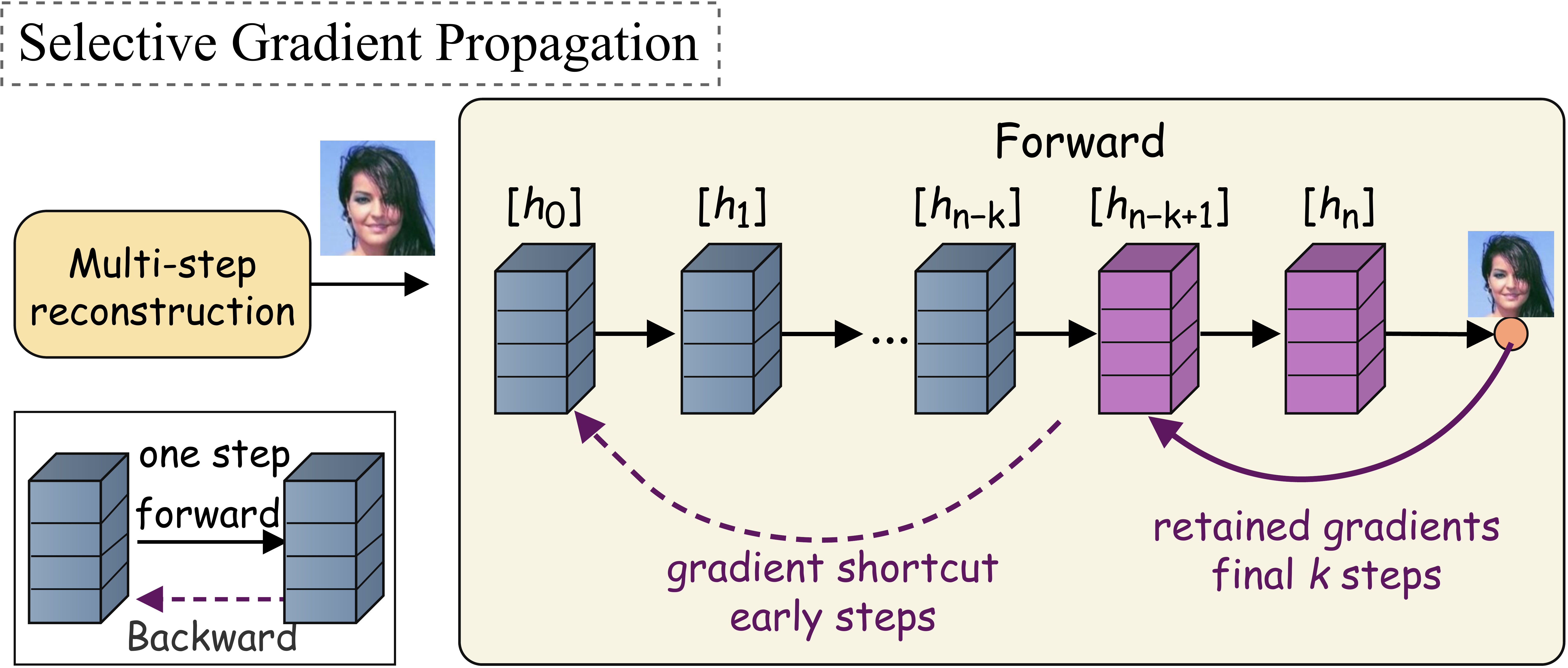}
  \caption{Selective Gradient Propagation (SGP). Forward reconstruction is unchanged. Selected terminal steps in each reconstruction segment retain their local computation graphs, while earlier steps use identity matrices to approximate their local Jacobians.}
  \label{fig:sgp}
\end{figure}

\textbf{Selective Gradient Propagation.} Full backpropagation through iterative reconstruction incurs prohibitive memory overhead, whereas detaching the reconstruction prevents recovery gradients from reaching the watermark encoder. To address this, we adopt SGP (Fig.~\ref{fig:sgp}), which keeps the forward pass unchanged, approximates the Jacobians of early steps as identity mappings, and retains the local computation graphs of selected terminal steps.

For a reconstruction step $\mathbf{h}_{n+1} = \Psi_n(\mathbf{h}_n)$, let $\mathcal{K}$ contain the steps retaining their local computation graphs. We define

\begin{equation}
  \overline{\mathbf{h}}_{n+1}
  =
  \begin{cases}
    \Psi_n(\mathbf{h}_n),
    & n\in\mathcal{K},
    \\
    \mathbf{h}_n
    +
    \operatorname{sg}
    \!\left(
      \Psi_n(\mathbf{h}_n)-\mathbf{h}_n
    \right),
    & n\notin\mathcal{K}.
  \end{cases}
  \label{eq:selective_propagation}
\end{equation}

For $n \notin \mathcal{K}$, the forward value is unchanged, but the local Jacobian is replaced with the identity. The identity approximation maintains the gradient path through early steps without retaining their internal computation graphs for the final recovery loss. We select a small number of terminal steps within each iterative reconstruction segment. The reconstruction settings and memory measurements for LSR inversion and sampling and OGR reconstruction are provided in Appendix~\ref{sec:sgp_end_to_end}.

\subsection{Forensic Recovery Constraint}
\label{sec:frc}

To preserve watermark recoverability when deepfake manipulation occurs after ISC transmission, we apply the FRC mechanism to the reconstructed output $\widetilde{\mathbf{x}}_r$. At each training iteration with FRC enabled, we randomly sample one frozen deepfake operator $\mathcal{M}(\cdot)$ and apply the same operator to both the directly watermarked image $\mathbf{x}_w$ and the reconstructed image $\widetilde{\mathbf{x}}_r$. We define the FRC loss on the latter branch.

\begin{equation}
  \widetilde{\mathbf{x}}_{f}
  =
  \mathcal{M}(\widetilde{\mathbf{x}}_{r}),
  \qquad
  \mathcal{L}_{\mathrm{FRC}}
  =
  \frac{1}{L}
  \left\|
  D(\widetilde{\mathbf{x}}_{f})-\mathbf{w}
  \right\|_{2}^{2}.
  \label{eq:frc_loss}
\end{equation}

We supervise the shared decoder $D$ to recover the original message $\mathbf{w}$ from $\widetilde{\mathbf{x}}_f$. Together with the ASR mechanism and the SGP strategy, this joint supervision trains the encoder and decoder to handle both ISC reconstruction and subsequent manipulation.

\subsection{Overall Objective}
\label{sec:objective}

Throughout this section, $\lambda_{(\cdot)}$ denotes the balancing weight for its respective loss term.

\textbf{Baseline and Total Objectives.} To preserve visual fidelity (using MSE and LPIPS~\cite{zhang2018lpips}) while ensuring watermark recovery from watermarked and directly manipulated images, we define $\mathcal{L}_{\mathrm{base}}$ and combine it with the ASR and FRC losses to obtain $\mathcal{L}_{\mathrm{total}}$.

\begin{equation}
  \begin{aligned}
    \mathcal{L}_{\mathrm{base}}
    ={}&
    \lambda_{\mathrm{pix}}
    \operatorname{MSE}(\mathbf{x},\mathbf{x}_w)
    +
    \lambda_{\mathrm{per}}
    \operatorname{LPIPS}(\mathbf{x},\mathbf{x}_w)
    \\
    &+
    \frac{\lambda_{\mathrm{msg}}}{L}
    \left\|
    D(\mathbf{x}_w)-\mathbf{w}
    \right\|_2^2
    \\
    &+
    \frac{\lambda_{\mathrm{df}}}{L}
    \left\|
    D(\mathcal{M}(\mathbf{x}_w))-\mathbf{w}
    \right\|_2^2,
    \\[1mm]
    \mathcal{L}_{\mathrm{sem}}
    ={}&
    \lambda_{\mathrm{ASR}}^{(\xi)}
    \mathcal{L}_{\mathrm{ASR}}
    +
    \lambda_{\mathrm{FRC}}
    \mathcal{L}_{\mathrm{FRC}},
    \\
    \mathcal{L}_{\mathrm{total}}
    ={}&
    \mathcal{L}_{\mathrm{base}}
    +
    \mathcal{L}_{\mathrm{sem}},
  \end{aligned}
  \label{eq:training_objective}
\end{equation}

where $\lambda_{\mathrm{ASR}}^{(\xi)}$ depends on the sampled surrogate $\xi$, while in Fig.~\ref{fig:framework} $\ell$ denotes $\mathcal{L}$ with $\lambda_a = \lambda_{\mathrm{ASR}}^{(\xi)}$ and $\lambda_f = \lambda_{\mathrm{FRC}}$.

\textbf{Three-Stage Training.} In practice, we optimize the model in three stages. Stage 1 trains the baseline using $\mathcal{L}_{\mathrm{base}}$, Stage 2 incorporates the ASR mechanism, and Stage 3 further incorporates the FRC mechanism while retaining the preceding objectives.

\newlength{\bercolwidth}
\newcommand{\metrichead}[2]{\mbox{#1\,#2}}
\newcommand{\berstub}[1]{\makebox[38pt][l]{#1}}
\newcommand{\methodhead}[1]{\makebox[\bercolwidth][c]{\fontsize{5.1}{5.2}\selectfont #1}}
\newcommand{\ourshead}{\methodhead{\textbf{Ours}}}
\newcommand{\numcell}[1]{\makebox[\bercolwidth][c]{\makebox[2.6em][r]{#1}}}

\begin{table*}[t]
  \centering
  \caption{Average BER (\%) on CelebA-HQ under ISC (C1), direct deepfake manipulation (C2), and ISC followed by deepfake manipulation (C3). C1 and C3 average four ISC systems. C2 averages four deepfake operators. Avg. is the mean of C1--C3.}
  \label{tab:mean_ber}
  \fontsize{6.5}{7.2}\selectfont
  \setlength{\tabcolsep}{0pt}
  \setlength{\bercolwidth}{\dimexpr(\textwidth-44pt)/18\relax}
  \renewcommand{\arraystretch}{1.08}
  \begin{tabular}{@{}l@{\hspace{1pt}}*{11}{c}@{\hspace{5pt}}*{7}{c}@{}}
    \toprule
    & \multicolumn{11}{c}{$256\times256$} & \multicolumn{7}{c}{$128\times128$} \\
    \cmidrule(lr){2-12} \cmidrule(l){13-19}
    \berstub{Metric}
    & \methodhead{DiffMark}
    & \methodhead{SepMark}
    & \methodhead{MEA}
    & \methodhead{LampMark}
    & \methodhead{FaceSigns}
    & \methodhead{WaveGuard}
    & \methodhead{MBRS}
    & \methodhead{KAD-Net}
    & \methodhead{HiDDeN}
    & \methodhead{LIDMark}
    & \ourshead
    & \methodhead{DiffMark}
    & \methodhead{SepMark}
    & \methodhead{LampMark}
    & \methodhead{WaveGuard}
    & \methodhead{KAD-Net}
    & \methodhead{LIDMark}
    & \ourshead \\
    \midrule
    \berstub{C1} & \numcell{28.44} & \numcell{26.94} & \numcell{20.90} & \numcell{19.97} & \numcell{35.46} & \numcell{45.82} & \numcell{33.49} & \numcell{\underline{17.89}} & \numcell{44.23} & \numcell{23.26} & \numcell{\textbf{\phantom{0}4.15}} & \numcell{25.19} & \numcell{19.92} & \numcell{40.02} & \numcell{48.84} & \numcell{\underline{19.08}} & \numcell{27.62} & \numcell{\textbf{\phantom{0}7.62}} \\
    \berstub{C2} & \numcell{\phantom{0}2.50} & \numcell{12.43} & \numcell{10.73} & \numcell{\phantom{0}1.91} & \numcell{53.48} & \numcell{24.89} & \numcell{19.98} & \numcell{\phantom{0}7.35} & \numcell{30.97} & \numcell{\phantom{0}\underline{1.32}} & \numcell{\textbf{\phantom{0}0.98}} & \numcell{\phantom{0}1.32} & \numcell{\phantom{0}4.62} & \numcell{\phantom{0}1.16} & \numcell{13.66} & \numcell{\phantom{0}1.12} & \numcell{\textbf{\phantom{0}0.11}} & \numcell{\phantom{0}\underline{1.05}} \\
    \berstub{C3} & \numcell{36.06} & \numcell{37.32} & \numcell{36.22} & \numcell{\underline{24.87}} & \numcell{54.36} & \numcell{49.81} & \numcell{44.27} & \numcell{35.55} & \numcell{49.05} & \numcell{30.69} & \numcell{\textbf{14.44}} & \numcell{29.74} & \numcell{\underline{26.85}} & \numcell{41.82} & \numcell{42.62} & \numcell{27.04} & \numcell{30.75} & \numcell{\textbf{16.02}} \\
    \berstub{Avg.} & \numcell{22.33} & \numcell{25.56} & \numcell{22.62} & \numcell{\underline{15.58}} & \numcell{47.77} & \numcell{40.17} & \numcell{32.58} & \numcell{20.26} & \numcell{41.42} & \numcell{18.42} & \numcell{\textbf{\phantom{0}6.52}} & \numcell{18.75} & \numcell{17.13} & \numcell{27.67} & \numcell{35.04} & \numcell{\underline{15.75}} & \numcell{19.49} & \numcell{\textbf{\phantom{0}8.23}} \\
    \bottomrule
  \end{tabular}
\end{table*}

\begin{table*}[!t]
  \centering
  \caption{C1 BER (\%) on CelebA-HQ across four ISC systems. Avg. is the mean over systems.}
  \label{tab:c1_systems}
  \fontsize{6.5}{7.2}\selectfont
  \setlength{\tabcolsep}{0pt}
  \setlength{\bercolwidth}{\dimexpr(\textwidth-44pt)/18\relax}
  \renewcommand{\arraystretch}{1.08}
  \begin{tabular}{@{}l@{\hspace{1pt}}*{11}{c}@{\hspace{5pt}}*{7}{c}@{}}
    \toprule
    & \multicolumn{11}{c}{$256\times256$} & \multicolumn{7}{c}{$128\times128$} \\
    \cmidrule(lr){2-12} \cmidrule(l){13-19}
    \berstub{ISC system}
    & \methodhead{DiffMark}
    & \methodhead{SepMark}
    & \methodhead{MEA}
    & \methodhead{LampMark}
    & \methodhead{FaceSigns}
    & \methodhead{WaveGuard}
    & \methodhead{MBRS}
    & \methodhead{KAD-Net}
    & \methodhead{HiDDeN}
    & \methodhead{LIDMark}
    & \ourshead
    & \methodhead{DiffMark}
    & \methodhead{SepMark}
    & \methodhead{LampMark}
    & \methodhead{WaveGuard}
    & \methodhead{KAD-Net}
    & \methodhead{LIDMark}
    & \ourshead \\
    \midrule
    \berstub{WITT} & \numcell{\phantom{0}2.02} & \numcell{\phantom{0}3.98} & \numcell{\phantom{0}0.86} & \numcell{\phantom{0}\underline{0.18}} & \numcell{\phantom{0}3.52} & \numcell{30.97} & \numcell{\phantom{0}4.61} & \numcell{\phantom{0}0.50} & \numcell{25.25} & \numcell{\phantom{0}0.50} & \numcell{\textbf{\phantom{0}0.12}} & \numcell{\phantom{0}2.63} & \numcell{\phantom{0}2.16} & \numcell{\phantom{0}9.39} & \numcell{37.67} & \numcell{\phantom{0}\underline{0.94}} & \numcell{\phantom{0}4.69} & \numcell{\textbf{\phantom{0}0.46}} \\
    \berstub{TF} & \numcell{47.44} & \numcell{46.07} & \numcell{46.82} & \numcell{50.40} & \numcell{54.66} & \numcell{50.08} & \numcell{49.73} & \numcell{\underline{42.94}} & \numcell{51.93} & \numcell{47.06} & \numcell{\textbf{\phantom{0}6.60}} & \numcell{45.08} & \numcell{\underline{43.90}} & \numcell{59.46} & \numcell{50.71} & \numcell{44.98} & \numcell{46.44} & \numcell{\textbf{14.11}} \\
    \berstub{SGD-JSCC} & \numcell{16.10} & \numcell{39.27} & \numcell{14.20} & \numcell{\phantom{0}\underline{0.46}} & \numcell{40.70} & \numcell{52.12} & \numcell{32.08} & \numcell{\phantom{0}6.62} & \numcell{50.60} & \numcell{\phantom{0}5.48} & \numcell{\textbf{\phantom{0}0.26}} & \numcell{10.06} & \numcell{11.79} & \numcell{50.72} & \numcell{49.95} & \numcell{\phantom{0}\underline{9.43}} & \numcell{21.02} & \numcell{\textbf{\phantom{0}3.88}} \\
    \berstub{DiffCom} & \numcell{48.19} & \numcell{\underline{18.44}} & \numcell{21.72} & \numcell{28.82} & \numcell{42.97} & \numcell{50.10} & \numcell{47.55} & \numcell{21.48} & \numcell{49.13} & \numcell{40.00} & \numcell{\textbf{\phantom{0}9.63}} & \numcell{42.98} & \numcell{21.83} & \numcell{40.50} & \numcell{57.02} & \numcell{\underline{20.98}} & \numcell{38.33} & \numcell{\textbf{12.04}} \\
    \berstub{Avg.} & \numcell{28.44} & \numcell{26.94} & \numcell{20.90} & \numcell{19.97} & \numcell{35.46} & \numcell{45.82} & \numcell{33.49} & \numcell{\underline{17.89}} & \numcell{44.23} & \numcell{23.26} & \numcell{\textbf{\phantom{0}4.15}} & \numcell{25.19} & \numcell{19.92} & \numcell{40.02} & \numcell{48.84} & \numcell{\underline{19.08}} & \numcell{27.62} & \numcell{\textbf{\phantom{0}7.62}} \\
    \bottomrule
  \end{tabular}
\end{table*}

\setcounter{figure}{4}
\begin{figure}[!t]
  \centering
  \includegraphics[width=\columnwidth]{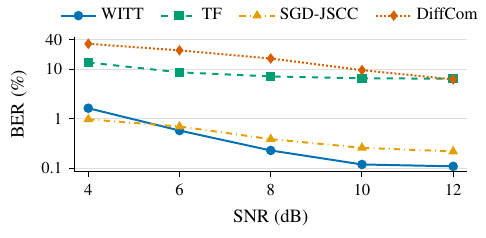}
  \caption{C1 BER versus SNR on CelebA-HQ ($256\times256$, 128 bits, fixed ISCMark model, logarithmic BER axis).}
  \label{fig:snr_analysis}
\end{figure}

\begin{table*}[t]
  \caption{C3 BER (\%) on CelebA-HQ after ISC reconstruction and deepfake manipulation. Each entry averages four deepfake operators. Avg. averages all 16 ISC--deepfake pairs.}
  \label{tab:c3_systems}
  \centering
  \fontsize{6.5}{7.2}\selectfont
  \setlength{\tabcolsep}{0pt}
  \setlength{\bercolwidth}{\dimexpr(\textwidth-44pt)/18\relax}
  \renewcommand{\arraystretch}{1.08}
  \begin{tabular}{@{}l@{\hspace{1pt}}*{11}{c}@{\hspace{5pt}}*{7}{c}@{}}
    \toprule
    & \multicolumn{11}{c}{$256\times256$} & \multicolumn{7}{c}{$128\times128$} \\
    \cmidrule(lr){2-12} \cmidrule(l){13-19}
    \berstub{ISC system}
    & \methodhead{DiffMark}
    & \methodhead{SepMark}
    & \methodhead{MEA}
    & \methodhead{LampMark}
    & \methodhead{FaceSigns}
    & \methodhead{WaveGuard}
    & \methodhead{MBRS}
    & \methodhead{KAD-Net}
    & \methodhead{HiDDeN}
    & \methodhead{LIDMark}
    & \ourshead
    & \methodhead{DiffMark}
    & \methodhead{SepMark}
    & \methodhead{LampMark}
    & \methodhead{WaveGuard}
    & \methodhead{KAD-Net}
    & \methodhead{LIDMark}
    & \ourshead \\
    \midrule
    \berstub{WITT} & \numcell{16.77} & \numcell{22.20} & \numcell{20.97} & \numcell{\phantom{0}\underline{4.45}} & \numcell{54.08} & \numcell{47.16} & \numcell{34.81} & \numcell{18.75} & \numcell{39.60} & \numcell{\phantom{0}9.43} & \numcell{\textbf{\phantom{0}4.30}} & \numcell{\phantom{0}4.75} & \numcell{\phantom{0}6.89} & \numcell{12.07} & \numcell{18.43} & \numcell{\phantom{0}\underline{3.94}} & \numcell{\phantom{0}5.37} & \numcell{\textbf{\phantom{0}3.78}} \\
    \berstub{TF} & \numcell{48.59} & \numcell{48.90} & \numcell{48.84} & \numcell{52.78} & \numcell{54.61} & \numcell{50.85} & \numcell{49.86} & \numcell{48.70} & \numcell{52.68} & \numcell{\underline{47.85}} & \numcell{\textbf{27.34}} & \numcell{46.19} & \numcell{\underline{45.21}} & \numcell{59.49} & \numcell{50.30} & \numcell{46.27} & \numcell{46.97} & \numcell{\textbf{23.91}} \\
    \berstub{SGD-JSCC} & \numcell{30.14} & \numcell{33.33} & \numcell{31.17} & \numcell{\phantom{0}\underline{8.29}} & \numcell{54.46} & \numcell{51.22} & \numcell{42.51} & \numcell{28.82} & \numcell{52.30} & \numcell{19.21} & \numcell{\textbf{\phantom{0}6.27}} & \numcell{23.20} & \numcell{24.69} & \numcell{54.80} & \numcell{50.26} & \numcell{\underline{22.81}} & \numcell{29.41} & \numcell{\textbf{14.64}} \\
    \berstub{DiffCom} & \numcell{48.75} & \numcell{44.84} & \numcell{43.90} & \numcell{\underline{33.97}} & \numcell{54.28} & \numcell{50.01} & \numcell{49.90} & \numcell{45.95} & \numcell{51.64} & \numcell{46.30} & \numcell{\textbf{19.84}} & \numcell{44.82} & \numcell{\underline{30.61}} & \numcell{40.92} & \numcell{51.48} & \numcell{35.12} & \numcell{41.24} & \numcell{\textbf{21.76}} \\
    \berstub{Avg.} & \numcell{36.06} & \numcell{37.32} & \numcell{36.22} & \numcell{\underline{24.87}} & \numcell{54.36} & \numcell{49.81} & \numcell{44.27} & \numcell{35.55} & \numcell{49.05} & \numcell{30.69} & \numcell{\textbf{14.44}} & \numcell{29.74} & \numcell{\underline{26.85}} & \numcell{41.82} & \numcell{42.62} & \numcell{27.04} & \numcell{30.75} & \numcell{\textbf{16.02}} \\
    \bottomrule
  \end{tabular}
\end{table*}

\begin{table*}[t]
  \centering
  \caption{Cross-dataset evaluation on LFW without fine-tuning. Results are reported for $256\times256$ images with 128-bit messages and $128\times128$ images with 30-bit messages. C1--C3 denote average BER (\%), and Avg. denotes their mean.}
  \label{tab:cross_dataset}
  \fontsize{7.6}{8.3}\selectfont
  \setlength{\tabcolsep}{2.2pt}
  \renewcommand{\arraystretch}{1.08}
  \begin{tabular*}{\textwidth}{@{\extracolsep{\fill}}l*{6}{c}*{6}{c}@{}}
    \toprule
    & \multicolumn{6}{c}{$256\times256$} & \multicolumn{6}{c}{$128\times128$} \\
    \cmidrule(lr){2-7} \cmidrule(l){8-13}
    Dataset
      & \metrichead{PSNR}{$\uparrow$}
      & \metrichead{SSIM}{$\uparrow$}
      & \metrichead{C1}{BER $\downarrow$}
      & \metrichead{C2}{BER $\downarrow$}
      & \metrichead{C3}{BER $\downarrow$}
      & \metrichead{Avg.}{BER $\downarrow$}
      & \metrichead{PSNR}{$\uparrow$}
      & \metrichead{SSIM}{$\uparrow$}
      & \metrichead{C1}{BER $\downarrow$}
      & \metrichead{C2}{BER $\downarrow$}
      & \metrichead{C3}{BER $\downarrow$}
      & \metrichead{Avg.}{BER $\downarrow$} \\
    \midrule
    CelebA-HQ & 40.05 & 0.98 & 4.15 & 0.98 & 14.44 & 6.52 & 41.06 & 0.98 & 7.62 & 1.05 & 16.02 & 8.23 \\
    LFW       & 40.57 & 0.97 & 2.19 & 1.07 & 13.29 & 5.52 & 40.91 & 0.97 & 7.48 & 3.33 & 16.85 & 9.22 \\
    \bottomrule
  \end{tabular*}
\end{table*}

\begin{table}[!t]
\captionof{table}{Visual quality on CelebA-HQ at $128\times128$ and $256\times256$ resolutions. W.L. denotes watermark length in bits, except for LIDMark's landmark-identity payload dimension.}
  \label{tab:fidelity}
  \centering
  \fontsize{8}{8.6}\selectfont
  \setlength{\tabcolsep}{1.8pt}
  \renewcommand{\arraystretch}{1.04}
    \begin{tabular*}{\linewidth}{@{\extracolsep{\fill}}lcccc@{}}
      \toprule
      Model & \shortstack{Image\\Size} & \shortstack{W.L.} & \metrichead{PSNR}{$\uparrow$} & \metrichead{SSIM}{$\uparrow$} \\
      \midrule
      DiffMark & $128\times128$ & 30 & 40.10 & 0.96 \\
      SepMark & $128\times128$ & 30 & 38.56 & 0.96 \\
      LampMark & $128\times128$ & 64 & 38.63 & 0.97 \\
      WaveGuard & $128\times128$ & 30 & 40.12 & 0.97 \\
      KAD-Net & $128\times128$ & 30 & 39.93 & 0.96 \\
      LIDMark & $128\times128$ & 152 & \underline{40.22} & \textbf{0.99} \\
      \textbf{Ours} & $128\times128$ & 30 & \textbf{41.06} & \underline{0.98} \\
      \midrule
      DiffMark & $256\times256$ & 128 & 39.92 & 0.97 \\
      SepMark & $256\times256$ & 128 & 38.43 & 0.96 \\
      MEA & $256\times256$ & 128 & 38.19 & 0.96 \\
      LampMark & $256\times256$ & 128 & 35.82 & 0.96 \\
      FaceSigns & $256\times256$ & 128 & 32.23 & 0.92 \\
      WaveGuard & $256\times256$ & 128 & 38.84 & 0.95 \\
      MBRS & $256\times256$ & 128 & 36.34 & 0.89 \\
      KAD-Net & $256\times256$ & 128 & 38.80 & 0.96 \\
      HiDDeN & $256\times256$ & 30 & 32.98 & 0.96 \\
      LIDMark & $256\times256$ & 152 & \textbf{42.24} & \textbf{0.99} \\
      \textbf{Ours} & $256\times256$ & 128 & \underline{40.05} & \underline{0.98} \\
      \bottomrule
    \end{tabular*}
\end{table}

\section{Experiments}
\label{sec:experiments}

We evaluate ISCMark under ISC transmission and its cascade with deepfake manipulation. We further examine visual fidelity, cross-dataset generalization, the contributions of the proposed components, and the frequency characteristics of the learned embedding.

\subsection{Implementation Details}
\label{sec:experimental_setup}

\textbf{Datasets.}
CelebA-HQ~\cite{karras2018progressive} serves as the primary training dataset, with evaluation conducted on its official test set. For cross-dataset evaluation, we randomly select 2000 test images from LFW~\cite{huang2007lfw}. Images are resized to $128\times128$ and $256\times256$. We use 30-bit and 128-bit watermark messages at these two resolutions, respectively.

\textbf{Training Strategy.}
We train separate models at $128\times128$ and $256\times256$ using the three-stage strategy described in Sec.~\ref{sec:objective}. Detailed training settings are provided in Appendix~\ref{sec:training_details}.

\textbf{Baselines.}
We compare ISCMark with ten image watermarking and proactive forensic baselines: DiffMark~\cite{sun2026diffmark}, SepMark~\cite{wu2023sepmark}, MEA~\cite{jia2026mea}, LampMark~\cite{wang2024lampmark}, FaceSigns~\cite{neekhara2024facesigns}, WaveGuard~\cite{he2026waveguard}, MBRS~\cite{jia2021mbrs}, KAD-Net~\cite{he2026kadnet}, HiDDeN~\cite{zhu2018hidden}, and LIDMark~\cite{wu2026lidmark}. We use the SepMark-based variant from Jia et al., denoted as MEA throughout the experiments. At $128\times128$, we evaluate the six baselines that support this resolution, using the watermark lengths reported in Tab.~\ref{tab:fidelity}. For LIDMark, we compute BER on its 16-bit source identifier. All watermarking baselines are retrained on the same training set and resolutions using their released implementations and default training configurations.

\textbf{Evaluation Protocols.}
We evaluate four external ISC systems using their released implementations and pretrained models: WITT~\cite{yang2023witt}, TF~\cite{tang2025trainingfree}, SGD-JSCC~\cite{zhang2026sgdjscc}, and DiffCom~\cite{wang2025diffcom}, none of which are used during training. Unless otherwise specified, all ISC evaluations use an SNR of $10~\mathrm{dB}$. For deepfake manipulation, we use four pretrained operators, namely AttGAN~\cite{he2019attgan}, UniFace~\cite{xu2022uniface}, CSCS~\cite{huang2024identity}, and InfoSwap~\cite{gao2021information}, during training and in the main evaluations, while SimSwap~\cite{chen2020simswap} and DiffSwap~\cite{zhao2023diffswap} are held out for evaluation on unseen deepfake manipulations. Across these models, we consider three test scenarios. C1 denotes ISC transmission only, C2 denotes direct deepfake manipulation without ISC transmission, and C3 denotes ISC transmission followed by deepfake manipulation. We use BER to evaluate bit-level watermark recovery, and PSNR and SSIM to assess the quality of watermarked images. Results under common image distortions are provided in Appendix~\ref{sec:common_distortions}. Throughout the comparison tables, bold and underlined entries mark the best and second-best values within each reported comparison group, respectively.

\subsection{Robustness under ISC}
\label{sec:isc_robustness}
\label{sec:snr_analysis}

ISCMark achieves lower average BER across the evaluated external ISC systems under the tested communication settings. As shown in Tab.~\ref{tab:c1_systems}, ISCMark obtains the lowest average C1 BER of 4.15\% at $256\times256$ and 7.62\% at $128\times128$, compared with 17.89\% and 19.08\% for the best-performing baselines, respectively. The per-system results are consistent with this overall trend. For example, under TF at $256\times256$, ISCMark achieves a BER of 6.60\%, compared with 42.94\% for KAD-Net, the best-performing baseline in this setting.

\textbf{SNR Variations.}
Watermark recovery improves with increasing SNR without SNR-specific fine-tuning. Fig.~\ref{fig:snr_analysis} reports C1 BER on CelebA-HQ at $256\times256$ with 128-bit messages over SNRs of 4, 6, 8, 10, and $12~\mathrm{dB}$. WITT and SGD-JSCC remain below 2\% and 1\% BER, respectively, throughout this range. From 4 to $12~\mathrm{dB}$, BER decreases from 13.72\% to 6.45\% for TF and from 32.75\% to 6.26\% for DiffCom.

\subsection{Robustness against Deepfake Manipulation after ISC}
\label{sec:cascaded_robustness}

ISCMark achieves substantially lower C3 BER than the baselines under cascaded ISC transmission and deepfake manipulation. As shown in Tab.~\ref{tab:mean_ber}, LIDMark's average BER rises from 1.32\% under C2 to 30.69\% under C3 at $256\times256$, illustrating the extra difficulty of the cascaded setting. In Tab.~\ref{tab:c3_systems}, ISCMark obtains average C3 BERs of 14.44\% at $256\times256$ and 16.02\% at $128\times128$, which are 10.43 and 10.83 percentage points lower than the best-performing baselines, respectively. It also achieves the lowest C3 BER across all four ISC systems at $256\times256$. Results on the unseen deepfake models SimSwap and DiffSwap are provided in Appendix~\ref{sec:unseen_deepfake}. ISCMark attains the lowest average C2 BER across the two unseen models and the lowest C3 BER in seven of the eight combinations, indicating that its robustness is not limited to the training operators. Results for individual deepfake operators under C2 and C3 are provided in Appendix~\ref{sec:additional_quantitative_results}.

\subsection{Visual Quality}
\label{sec:visual_fidelity}

ISCMark maintains high visual fidelity while providing effective watermark recovery after ISC transmission. As shown in Tab.~\ref{tab:fidelity}, ISCMark achieves PSNRs of $40.05~\mathrm{dB}$ and $41.06~\mathrm{dB}$ at $256\times256$ and $128\times128$, respectively, with an SSIM of 0.98 at both resolutions. As shown in Fig.~\ref{fig:qualitative_results} (Appendix~\ref{sec:embedding_analysis}), the watermarked images closely resemble the cover images, with no noticeable visual artifacts.

\subsection{Cross-Dataset Evaluation}
\label{sec:cross_dataset}

ISCMark maintains watermark recoverability on LFW without fine-tuning. We directly evaluate the CelebA-HQ-trained models on LFW, as reported in Tab.~\ref{tab:cross_dataset}. At $256\times256$, the average C1 and C3 BERs are 2.19\% and 13.29\%, respectively. At $128\times128$, they are 7.48\% and 16.85\%. The watermarked images maintain PSNRs above $40~\mathrm{dB}$ and an SSIM of 0.97 at both resolutions.

\begin{table}[!t]
  \caption{Training-stage ablation at $256\times256$ with 128-bit messages. PSNR is reported in dB. C1--C3 and Avg. report mean BER (\%) for the three evaluation conditions and their average, respectively.}
  \label{tab:objective_ablation}
  \centering
  \fontsize{8.0}{9.2}\selectfont
  \setlength{\tabcolsep}{0.8pt}
  \renewcommand{\arraystretch}{1.00}
  \begin{tabular*}{\linewidth}{@{\extracolsep{\fill}}lcccccc@{}}
    \toprule
    & \multicolumn{2}{c}{Visual quality} & \multicolumn{4}{c}{BER (\%) $\downarrow$} \\
    \cmidrule(lr){2-3} \cmidrule(l){4-7}
    Configuration & \metrichead{PSNR}{$\uparrow$} & \metrichead{SSIM}{$\uparrow$} & C1 & C2 & C3 & Avg. \\
    \midrule
    \shortstack[l]{w/o ASR and FRC} & 38.72 & 0.98 & 28.03 & 4.61 & 32.37 & 21.67 \\
    \shortstack[l]{w/o FRC} & 40.22 & 0.98 & 5.10 & 1.52 & 20.95 & 9.19 \\
    \textbf{Full model} & 40.05 & 0.98 & 4.15 & 0.98 & 14.44 & 6.52 \\
    \bottomrule
  \end{tabular*}
\end{table}

\begin{table}[!t]
  \caption{Reconstruction-surrogate ablation at $256\times256$ with 128-bit messages. OGR and LSR denote Observation-Guided and Latent-State Reconstruction, respectively. The upper and lower blocks report overall performance and per-system C3 BER, respectively. The Avg. columns report the corresponding means.}
  \label{tab:proxy_ablation}
  \centering
  \fontsize{8.0}{9.2}\selectfont
  \setlength{\tabcolsep}{0pt}
  \newcommand{\ablcolwidth}{\dimexpr(\linewidth-50pt)/6\relax}
  \newcommand{\ablhead}[2]{\makebox[#1][c]{#2}}
  \newcommand{\ablvalue}[2]{\makebox[#1][c]{#2}}
  \newcommand{\ablconfig}[1]{\parbox[t]{50pt}{\raggedright #1}}
  \renewcommand{\arraystretch}{1.00}
  \begin{tabular}{@{}l@{}c@{}c@{}c@{}c@{}c@{}c@{}}
    \toprule
    \multicolumn{7}{c}{(a) Overall performance.} \\
    \midrule
    & \multicolumn{2}{c}{Visual quality} & \multicolumn{4}{c}{BER (\%) $\downarrow$} \\
    \cmidrule(lr){2-3} \cmidrule(l){4-7}
    Configuration & \ablhead{\ablcolwidth}{\metrichead{PSNR}{$\uparrow$}} & \ablhead{\ablcolwidth}{\metrichead{SSIM}{$\uparrow$}} & \ablhead{\ablcolwidth}{C1} & \ablhead{\ablcolwidth}{C2} & \ablhead{\ablcolwidth}{C3} & \ablhead{\ablcolwidth}{Avg.} \\
    \midrule
    \ablconfig{w/o OGR} & \ablvalue{\ablcolwidth}{40.02} & \ablvalue{\ablcolwidth}{0.98} & \ablvalue{\ablcolwidth}{11.48} & \ablvalue{\ablcolwidth}{0.59} & \ablvalue{\ablcolwidth}{19.13} & \ablvalue{\ablcolwidth}{10.40} \\
    \addlinespace[1pt]
    \ablconfig{w/o LSR} & \ablvalue{\ablcolwidth}{41.71} & \ablvalue{\ablcolwidth}{0.99} & \ablvalue{\ablcolwidth}{11.28} & \ablvalue{\ablcolwidth}{1.88} & \ablvalue{\ablcolwidth}{18.91} & \ablvalue{\ablcolwidth}{10.69} \\
    \addlinespace[1pt]
    \textbf{Full model} & \ablvalue{\ablcolwidth}{40.05} & \ablvalue{\ablcolwidth}{0.98} & \ablvalue{\ablcolwidth}{4.15} & \ablvalue{\ablcolwidth}{0.98} & \ablvalue{\ablcolwidth}{14.44} & \ablvalue{\ablcolwidth}{6.52} \\
    \bottomrule
  \end{tabular}

  \par\vspace{6pt}
  \begin{tabular*}{\linewidth}{@{\extracolsep{\fill}}lccccc@{}}
    \toprule
    \multicolumn{6}{c}{(b) C3 BER (\%) by ISC system.} \\
    \midrule
    Configuration & WITT & TF & SGD-JSCC & DiffCom & Avg. \\
    \midrule
    w/o OGR & 8.78 & 16.57 & 3.74 & 47.42 & 19.13 \\
    \addlinespace[1pt]
    w/o LSR & 5.17 & 45.01 & 10.18 & 15.28 & 18.91 \\
    \addlinespace[1pt]
    \textbf{Full model} & 4.30 & 27.34 & 6.27 & 19.84 & 14.44 \\
    \bottomrule
  \end{tabular*}
\end{table}

\newcounter{iscmarklastfigure}
\setcounter{iscmarklastfigure}{\value{figure}}
\setcounter{figure}{3}
\begin{figure}[!t]
  \centering
  \begin{subfigure}[t]{0.49\columnwidth}
    \centering
    \includegraphics[width=\linewidth]{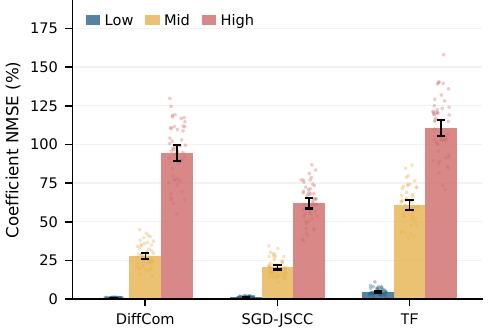}
    \caption{}
    \label{fig:isc_band_reconstruction}
  \end{subfigure}\hfill
  \begin{subfigure}[t]{0.49\columnwidth}
    \centering
    \includegraphics[width=\linewidth]{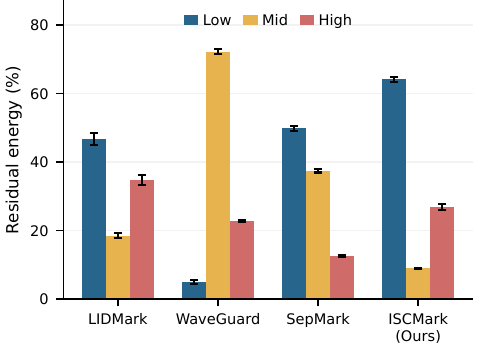}
    \caption{}
    \label{fig:watermark_band_energy}
  \end{subfigure}
  \caption{Frequency-domain analysis. (a) Band-wise normalized mean squared error (NMSE) of image reconstruction for three ISC systems. (b) Watermark residual-energy shares in the \mbox{low-,} \mbox{mid-,} and high-frequency bands for four methods. Bars show means over 50 images, with 95\% bootstrap confidence intervals.}
  \label{fig:frequency_analysis}
\end{figure}
\setcounter{figure}{\value{iscmarklastfigure}}

\subsection{Ablation Studies}
\label{sec:ablations}

All ablation experiments use $256\times256$ images and 128-bit messages. We first examine the models obtained at successive training stages in Tab.~\ref{tab:objective_ablation}. Incorporating the ASR mechanism reduces the average C1 BER from 28.03\% to 5.10\% and the average C3 BER from 32.37\% to 20.95\%. Further incorporating the FRC mechanism reduces C3 BER to 14.44\%, while the full model maintains a PSNR of $40.05~\mathrm{dB}$ and an SSIM of 0.98. We next examine the two reconstruction surrogates. In Tab.~\ref{tab:proxy_ablation}(a), removing OGR or LSR increases the four-system average C3 BER from 14.44\% to 19.13\% and 18.91\%, respectively. In Tab.~\ref{tab:proxy_ablation}(b), using LSR alone achieves a C3 BER of 16.57\% on TF, compared with 45.01\% when using OGR alone. On DiffCom, using OGR alone achieves 15.28\%, compared with 47.42\% for LSR alone. These results show that the two surrogates contribute differently across the external ISC systems, while their combination achieves the lowest average C3 BER. Finally, we assess the role of the SGP strategy in enabling end-to-end optimization through the reconstruction surrogates. Replacing SGP with all-step graph retention results in out-of-memory failures in both Stage~2 and Stage~3. Reconstruction settings and memory measurements are provided in Appendix~\ref{sec:sgp_end_to_end}.

\subsection{Semantic-Guided Embedding Analysis}
\label{sec:semantic_guided_embedding_analysis}

To examine whether the ASR mechanism guides watermark embedding toward information better preserved by ISC, we compare the frequency characteristics of image reconstruction in ISC and watermark residuals. Using 50 clean CelebA-HQ images at $256\times256$, we measure band-wise normalized mean squared error (NMSE) between the images and their reconstructions from DiffCom, SGD-JSCC, and TF over an AWGN channel at $10~\mathrm{dB}$ SNR. As shown in Fig.~\ref{fig:frequency_analysis}\subref*{fig:isc_band_reconstruction}, all three systems have lower reconstruction errors in the low-frequency band than in the mid- and high-frequency bands, suggesting that coarse structures are better preserved by ISC.

We then analyze the pre-transmission residuals, $\boldsymbol{\delta}=\mathbf{x}_w-\mathbf{x}$. As shown in Fig.~\ref{fig:frequency_analysis}\subref*{fig:watermark_band_energy}, ISCMark has the highest mean low-frequency energy share, reaching 64.10\% compared with 49.84\% for SepMark. This alignment is consistent with the learned embedding emphasizing image information better preserved during ISC transmission. It provides frequency-domain support for the embedding guidance introduced by the ASR mechanism. Additional spatial and frequency-domain analyses are provided in Appendix~\ref{sec:embedding_analysis}.

\section{Conclusion}
\label{sec:conclusion}

In this paper, we propose ISCMark, extending the proactive deepfake forensics to image semantic communication scenarios to facilitate image authenticity verification in future ISC-enabled networks. Extensive experiments indicate that ISCMark can perform robust image provenance tracing across multiple ISC systems and deepfake manipulation methods while preserving the visual imperceptibility of the watermark. We believe that this work offers valuable insights into trustworthy visual communication and may motivate future research on proactive forensics for video semantic communication.

{
    \small
    \setlength{\bibsep}{0pt}
    \bibliographystyle{ieeenat_fullname}
    \bibliography{main}
}

\clearpage
\appendix
\maketitlesupplementary

\section{SGP for End-to-End Training}
\label{sec:sgp_end_to_end}

The forward reconstruction remains unchanged under SGP. During the backward pass, the local Jacobians of early steps are approximated by identity matrices, and local computation graphs are retained only for selected terminal steps. Tab.~\ref{tab:sgp_retention} lists the forward steps and retained terminal steps. Full and SGP use identical reconstruction settings and both preserve the stop-gradient operation on the OGR observation-guidance term.

For ASR training, Stable Diffusion~1.5 is used as the LSR surrogate with five DDIM inversion steps before latent transmission, followed by five further inversion steps and 15 sampling steps. The normalized latent representation is packed into complex symbols before transmission.

For OGR, an FFHQ-pretrained diffusion checkpoint released with DPS~\cite{chung2023diffusion} and a frozen pretrained ADJSCC model are used. The OGR reconstruction consists of 20 steps, with observation guidance applied at every step except the last. The observation-guidance parameters in Eq.~(5) are set to $\zeta=0.25$, $\gamma=0.25$, and $\eta=1.0$.

Peak allocated GPU memory is measured separately for LSR and OGR to assess the memory requirements of end-to-end training with each surrogate. Under the settings described in Sec.~\ref{sec:training_details}, retaining the computation graph at every reconstruction step results in out-of-memory errors for both ASR and ASR+FRC. Under SGP, peak allocated GPU memory ranges from 29.97 to 33.13 GiB and remains within the available memory for both surrogates.

\section{Experimental Details}
\label{sec:training_details}

Training is implemented in PyTorch using AdamW~\cite{loshchilov2019adamw}. In Stage 1, the model trained at $256\times256$ pixels uses a batch size of 12 and an initial learning rate of $3\times10^{-5}$, while the model trained at $128\times128$ pixels uses a batch size of 8 and an initial learning rate of $3\times10^{-4}$. In Stage 2, both models use a batch size of 4 and an initial learning rate of $3\times10^{-4}$. In Stage 3, the batch size remains 4, and the initial learning rate is $3\times10^{-5}$.

The same loss weights in Eq.~(8) are used for models trained at $128\times128$ and $256\times256$ pixels. In Stage 1, $\lambda_{\mathrm{pix}}=\lambda_{\mathrm{msg}}=1$ and $\lambda_{\mathrm{df}}=0.1$, with all other weights set to zero. In Stage 2, $\lambda_{\mathrm{pix}}=4$, $\lambda_{\mathrm{per}}=0.1$, $\lambda_{\mathrm{df}}=0.2$, $\lambda_{\mathrm{ASR}}^{(\mathrm{lat})}=0.15$, and $\lambda_{\mathrm{ASR}}^{(\mathrm{obs})}=0.2$, while $\lambda_{\mathrm{msg}}$ and $\lambda_{\mathrm{FRC}}$ remain unchanged. In Stage 3, $\lambda_{\mathrm{FRC}}$ is set to $0.8$, with all other weights unchanged from Stage 2.

For both LSR and OGR, an AWGN channel at $10~\mathrm{dB}$ SNR is simulated. At each iteration, one deepfake operator is randomly selected from AttGAN, UniFace, CSCS, and InfoSwap, and its parameters remain fixed. SimSwap and DiffSwap are excluded from the training operator pool.

For the peak-memory comparison in Tab.~\ref{tab:sgp_memory}, the same starting checkpoint, fixed input images, random seed, and optimization settings are used for Full and SGP. Peak allocated GPU memory is measured on an NVIDIA A40 GPU with 48 GB of memory. Each run uses a batch size of 4 and keeps one reconstruction surrogate fixed throughout. All reported mean values are computed using full-precision measurements and then rounded to the displayed precision.

\begin{table}[htbp]
  \centering
  \caption{Forward reconstruction steps and retained terminal steps used by SGP in Stages 2 and 3. $N$ denotes the number of forward steps, and $k$ denotes the number of terminal steps retaining local computation graphs.}
  \label{tab:sgp_retention}
  \small
  \begin{tabular*}{\columnwidth}{@{\extracolsep{\fill}}lcc@{}}
    \toprule
    Reconstruction segment & \shortstack{Forward\\steps, $N$} & \shortstack{Retained terminal\\steps, $k$} \\
    \midrule
    LSR inversion & 10 & 5 \\
    LSR sampling & 15 & 5 \\
    OGR reconstruction & 20 & 3 \\
    \bottomrule
  \end{tabular*}
\end{table}

\begin{table}[htbp]
  \centering
  \caption{Peak allocated GPU memory for end-to-end watermark training with LSR or OGR fixed throughout each run. The image resolution is $256\times256$ pixels, the message length is 128 bits, and the batch size is four. OOM denotes an out-of-memory error.}
  \label{tab:sgp_memory}
  \small
  \setlength{\tabcolsep}{3pt}
  \begin{tabular*}{\columnwidth}{@{\extracolsep{\fill}}lccc@{}}
    \toprule
    Training stage & \shortstack{Reconstruction\\surrogate} & \shortstack{All-step graph\\retention} & \shortstack{SGP peak\\memory (GiB)} \\
    \midrule
    2: ASR & LSR & OOM & 32.41 \\
    2: ASR & OGR & OOM & 29.97 \\
    3: ASR + FRC & LSR & OOM & 33.13 \\
    3: ASR + FRC & OGR & OOM & 30.69 \\
    \bottomrule
  \end{tabular*}
\end{table}

\section{Robustness to Unseen Deepfake Manipulations}
\label{sec:unseen_deepfake}

To assess robustness to unseen deepfake manipulations, we evaluate ISCMark at an image resolution of $256\times256$ using 128-bit messages. Baseline watermark lengths follow the $256\times256$ entries in Tab.~\ref{tab:fidelity}, with BER for LIDMark computed on its 16-bit source identifier. SimSwap~\cite{chen2020simswap} and DiffSwap~\cite{zhao2023diffswap} are held out from training. For C3, the evaluation uses the same four ISC systems and $10~\mathrm{dB}$ AWGN setting as the main evaluation. For C2, the unseen deepfake operators are applied directly to the watermarked images. Across SimSwap and DiffSwap, the average C2 BER with ISCMark is 2.49\%, the lowest among the compared methods in Tab.~\ref{tab:unseen_c2}. For C3, the lowest BER is obtained in seven of the eight combinations of ISC systems and unseen deepfake operators in Tab.~\ref{tab:unseen_c3}.

\begin{table}[t]
  \centering
  \caption{C2 BER (\%) after unseen deepfake manipulation on CelebA-HQ images with a resolution of $256\times256$ pixels. Avg. is the mean over SimSwap and DiffSwap. Lower is better. Best and second-best results in each column are bold and underlined, respectively.}
  \label{tab:unseen_c2}
  \fontsize{8}{8.6}\selectfont
  \setlength{\tabcolsep}{3pt}
  \renewcommand{\arraystretch}{1.04}
  \begin{tabular*}{\linewidth}{@{\extracolsep{\fill}}lccc@{}}
    \toprule
    Method & SimSwap & DiffSwap & Avg. \\
    \midrule
    DiffMark & 8.70 & \underline{2.33} & 5.52 \\
    SepMark & 38.03 & 3.03 & 20.53 \\
    MEA & 36.72 & 2.92 & 19.82 \\
    WaveGuard & 50.14 & \textbf{2.03} & 26.09 \\
    LIDMark & \underline{2.62} & 3.31 & \underline{2.97} \\
    \textbf{Ours} & \textbf{1.68} & 3.30 & \textbf{2.49} \\
    \bottomrule
  \end{tabular*}
\end{table}

\begin{table}[t]
  \centering
  \caption{C3 BER (\%) after ISC transmission followed by unseen deepfake manipulation on CelebA-HQ images with a resolution of $256\times256$ pixels. Each entry lists SimSwap and DiffSwap results in that order. Best and second-best results for each operator within each ISC system are bold and underlined, respectively.}
  \label{tab:unseen_c3}
  \fontsize{8}{8.6}\selectfont
  \setlength{\tabcolsep}{1.8pt}
  \renewcommand{\arraystretch}{1.04}
  \begin{tabular*}{\linewidth}{@{\extracolsep{\fill}}lcccc@{}}
    \toprule
    Method & WITT & TF & SGD-JSCC & DiffCom \\
    \midrule
    DiffMark & 29.23 / 11.96 & \underline{47.80} / 47.46 & 34.40 / 22.79 & 49.47 / 46.50 \\
    SepMark & 38.86 / 4.42 & 48.14 / 48.76 & 51.47 / 48.73 & 43.62 / 28.83 \\
    MEA & 37.65 / \textbf{2.11} & 49.53 / \underline{47.18} & 52.66 / 50.78 & \underline{42.73} / \underline{28.72} \\
    WaveGuard & 49.35 / 37.27 & 50.19 / 47.61 & 52.93 / 52.24 & 51.44 / 49.63 \\
    LIDMark & \underline{10.00} / \underline{2.50} & 54.37 / 51.88 & \underline{24.38} / \underline{17.02} & 48.75 / 44.38 \\
    \textbf{Ours} & \textbf{7.07} / 4.45 & \textbf{35.17} / \textbf{14.72} & \textbf{10.02} / \textbf{6.29} & \textbf{24.48} / \textbf{12.70} \\
    \bottomrule
  \end{tabular*}
\end{table}

\section{Robustness to Common Image Distortions}
\label{sec:common_distortions}

Watermark recovery under common image distortions is evaluated on CelebA-HQ test images with a resolution of $256\times256$ pixels. Watermark lengths follow the corresponding entries in Tab.~\ref{tab:fidelity}. Following the released SepMark implementation~\cite{wu2023sepmark}, the evaluation includes identity mapping, nearest-neighbor downsampling by a factor of $0.5$ followed by upsampling, Gaussian blur with a $3\times3$ kernel and $\sigma=2$, median blur with a $3\times3$ kernel, and JPEG compression with quality factor 50 and 4:2:0 subsampling. Each condition is evaluated separately. Across the five conditions in Tab.~\ref{tab:common_distortions}, the average BER with ISCMark is 0.05\%, indicating reliable watermark recovery under the evaluated common image distortions.

\begin{table*}[t]
  \centering
  \caption{Watermark recovery BER (\%) under common image distortions on CelebA-HQ images with a resolution of $256\times256$ pixels. Avg. is the mean over the five conditions. Best and second-best averages are bold and underlined, respectively.}
  \label{tab:common_distortions}
  \fontsize{9}{10.5}\selectfont
  \setlength{\tabcolsep}{3pt}
  \renewcommand{\arraystretch}{1.16}
  \begin{tabular}{@{}l*{10}{c}@{}}
    \toprule
    Distortion & DiffMark & SepMark & MEA & LampMark & FaceSigns & WaveGuard & MBRS & KAD-Net & LIDMark & Ours \\
    \midrule
    Identity & 0.00\% & 0.00\% & 0.05\% & 0.07\% & 0.03\% & 0.00\% & 0.00\% & 0.00\% & 0.00\% & 0.00\% \\
    Resize & 0.01\% & 3.40\% & 0.05\% & 0.07\% & 1.67\% & 0.00\% & 0.87\% & 0.00\% & 0.00\% & 0.01\% \\
    Gaussian blur & 0.01\% & 0.04\% & 0.05\% & 0.05\% & 0.09\% & 0.00\% & 3.39\% & 0.00\% & 0.00\% & 0.01\% \\
    Median blur & 0.01\% & 0.03\% & 0.06\% & 0.06\% & 0.09\% & 0.00\% & 2.76\% & 0.00\% & 0.00\% & 0.01\% \\
    JPEG & 10.52\% & 0.10\% & 0.11\% & 1.39\% & 1.54\% & 41.66\% & 0.61\% & 0.77\% & 6.94\% & 0.23\% \\
    \midrule
    Avg. & 2.11\% & 0.71\% & \underline{0.07\%} & 0.33\% & 0.68\% & 8.33\% & 1.53\% & 0.15\% & 1.39\% & \textbf{0.05\%} \\
    \bottomrule
  \end{tabular}
\end{table*}

\section{Additional Quantitative Results}
\label{sec:additional_quantitative_results}

We further examine watermark recovery under individual deepfake operators on CelebA-HQ images at $256\times256$ pixels. Watermark lengths follow the corresponding entries in Tab.~\ref{tab:fidelity}. Under direct manipulation, the average BER with ISCMark is 0.98\%, the lowest among the compared methods in Tab.~\ref{tab:supp_c2}. After ISC transmission, the BER with ISCMark, averaged over the four ISC systems, ranges from 12.79\% to 16.86\% across AttGAN, UniFace, CSCS, and InfoSwap. For each operator, this average is lower than the corresponding baseline averages reported in Tab.~\ref{tab:supp_c3_operator}. Thus, the overall C3 advantage extends across all four evaluated deepfake operators.

\begin{table}[t]
  \centering
\caption{C2 BER (\%) after direct deepfake manipulation on CelebA-HQ images with a resolution of $256\times256$ pixels. Avg. is the mean over the four deepfake operators. Lower is better. Best and second-best averages are bold and underlined, respectively.}
    \label{tab:supp_c2}
    \fontsize{9}{10.2}\selectfont
    \setlength{\tabcolsep}{3pt}
    \renewcommand{\arraystretch}{1.08}
    \begin{tabular*}{\columnwidth}{@{\extracolsep{\fill}}lccccc@{}}
      \toprule
      Method & \shortstack{AttGAN} & \shortstack{UniFace} & \shortstack{CSCS} & \shortstack{InfoSwap} & Avg. \\
      \midrule
      DiffMark & 1.36 & 2.44 & 0.51 & 5.69 & 2.50 \\
      SepMark & 1.35 & 35.98 & 2.46 & 9.95 & 12.43 \\
      MEA & 0.54 & 35.74 & 1.70 & 4.94 & 10.73 \\
      LampMark & 1.06 & 3.98 & 0.26 & 2.34 & 1.91 \\
      FaceSigns & 50.03 & 54.66 & 54.53 & 54.69 & 53.48 \\
      WaveGuard & 43.50 & 51.28 & 0.02 & 4.76 & 24.89 \\
      MBRS & 16.10 & 49.12 & 1.99 & 12.71 & 19.98 \\
      KAD-Net & 0.69 & 22.56 & 1.19 & 4.95 & 7.35 \\
      HiDDeN & 38.97 & 40.76 & 23.10 & 21.05 & 30.97 \\
      LIDMark & 4.59 & 0.29 & 0.00 & 0.39 & \underline{1.32} \\
      \textbf{Ours} & 1.11 & 0.34 & 0.34 & 2.13 & \textbf{0.98} \\
      \bottomrule
    \end{tabular*}
\end{table}

\begin{table}[t]
  \centering
\caption{C3 BER (\%) grouped by subsequent deepfake operator on CelebA-HQ images with a resolution of $256\times256$ pixels. Each operator column reports the mean BER over the four ISC systems. Avg. is the mean over all 16 combinations. Lower is better. Best and second-best averages are bold and underlined, respectively.}
    \label{tab:supp_c3_operator}
    \fontsize{9}{10.2}\selectfont
    \setlength{\tabcolsep}{3pt}
    \renewcommand{\arraystretch}{1.08}
    \begin{tabular*}{\columnwidth}{@{\extracolsep{\fill}}lccccc@{}}
      \toprule
      Method & \shortstack{AttGAN} & \shortstack{UniFace} & \shortstack{CSCS} & \shortstack{InfoSwap} & Avg. \\
      \midrule
      DiffMark & 37.09 & 35.96 & 34.60 & 36.60 & 36.06 \\
      SepMark & 30.28 & 44.03 & 35.84 & 39.12 & 37.32 \\
      MEA & 30.00 & 43.97 & 34.48 & 36.44 & 36.22 \\
      LampMark & 25.93 & 25.73 & 23.49 & 24.33 & \underline{24.87} \\
      FaceSigns & 53.43 & 54.66 & 54.65 & 54.69 & 54.36 \\
      WaveGuard & 50.06 & 50.91 & 47.49 & 50.78 & 49.81 \\
      MBRS & 42.82 & 49.83 & 41.41 & 43.01 & 44.27 \\
      KAD-Net & 30.02 & 39.72 & 33.55 & 38.93 & 35.55 \\
      HiDDeN & 51.03 & 50.25 & 48.36 & 46.58 & 49.05 \\
      LIDMark & 37.82 & 28.62 & 28.36 & 27.97 & 30.69 \\
      \textbf{Ours} & 16.86 & 13.16 & 12.79 & 14.94 & \textbf{14.44} \\
      \bottomrule
    \end{tabular*}
\end{table}

\section{Spatial and Frequency-Domain Analysis of Watermark Embedding}
\label{sec:embedding_analysis}

\begin{figure*}[t]
  \centering
  \includegraphics[width=\textwidth,keepaspectratio]{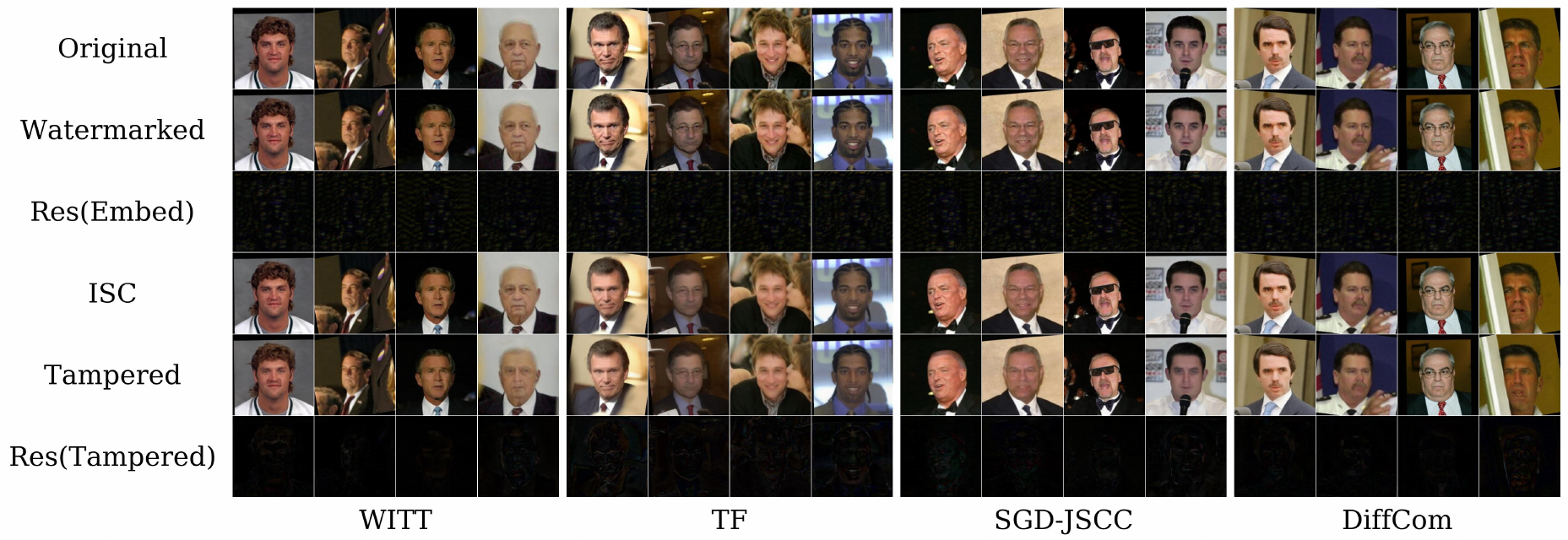}
  \caption{Visual comparison of images and residuals for ISCMark after ISC transmission and deepfake manipulation. Rows show the original image $\mathbf{x}$, watermarked image $\mathbf{x}_w$, embedding residual $|\mathbf{x}-\mathbf{x}_w|$, image after ISC reconstruction $\mathbf{x}_r$, image after deepfake manipulation $\mathbf{x}_f$, and the residual relative to the watermarked image $|\mathbf{x}_f-\mathbf{x}_w|$. Each ISC system group contains AttGAN, UniFace, CSCS, and InfoSwap from left to right. The input image resolution is $256\times256$ pixels.}
  \label{fig:qualitative_results}
\end{figure*}

\begin{figure*}[!t]
  \centering
  \includegraphics[width=\textwidth]{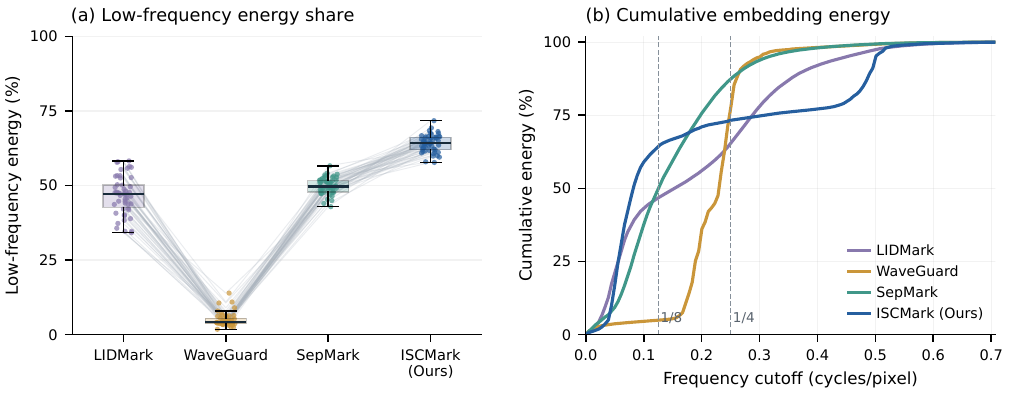}
  \caption{Image-level embedding energy distributions. (a) Low-frequency energy shares below 1/8 cycles/pixel, with gray lines connecting the same image across methods. (b) Cumulative energy curves, normalized per image and averaged over the same 50 randomly selected CelebA-HQ images. Dashed lines mark 1/8 and 1/4 cycles/pixel.}
  \label{fig:embedding_frequency_supp}
\end{figure*}

\subsection{Analysis Setup}

The analysis uses the same 50 randomly selected CelebA-HQ images with a resolution of $256\times256$ pixels for reconstruction and embedding measurements. LIDMark uses a 152-dimensional landmark-identity payload, of which 16 bits encode the source identifier. BER is computed only on these 16 bits in the main evaluation, whereas the frequency analysis uses the complete payload. The other methods use 128-bit messages.

For frequency analysis, the mean of each RGB channel is removed, and the squared DFT magnitudes are summed over channels. The low-, mid-, and high-frequency bands are $0<f<1/8$, $1/8\leq f<1/4$, and $f\geq1/4$ cycles/pixel, respectively. Band-wise reconstruction NMSE is the reconstruction-error energy divided by the energy of the original image within the same band. Embedding energy shares are normalized by each image's total non-DC residual energy. All metrics are computed per image and averaged with equal weights. The 95\% confidence intervals are estimated by bootstrap resampling of images, with paired resampling for method comparisons. Box plots show the median and interquartile range, with whiskers extending to the most extreme observations within 1.5 times the interquartile range of the lower and upper quartiles.

\subsection{Spatial and Spectral Patterns}

\begin{figure*}[!t]
  \centering
  \includegraphics[width=0.76\textwidth]{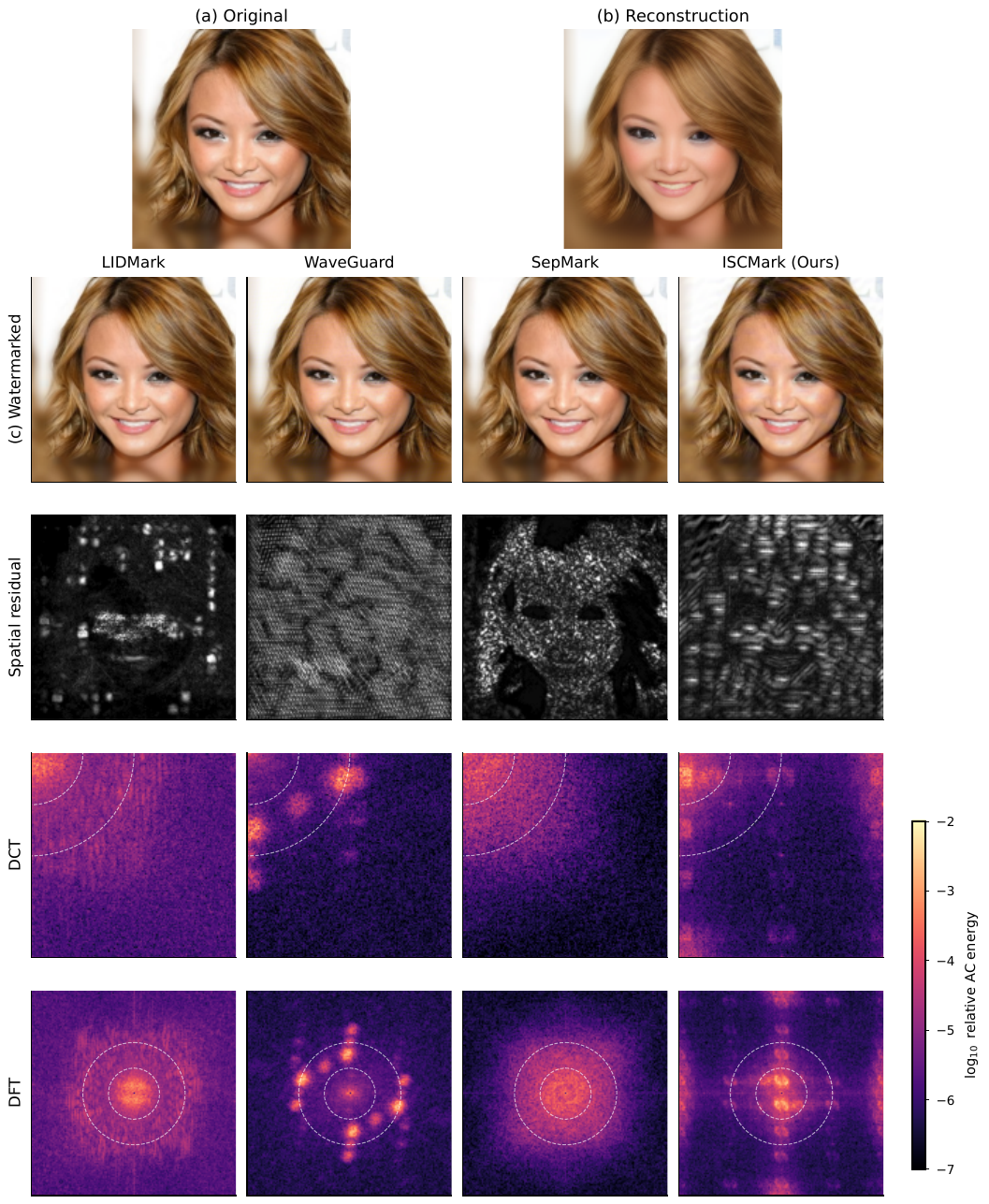}
  \caption{Spatial and spectral visualization of watermark embedding. (a) Original image. (b) TF reconstruction of the original image. (c) Watermarked images, spatial residual magnitudes, and residual DCT and DFT spectra for four methods. Residual maps are normalized separately. Spectra share a logarithmic color scale. Dashed boundaries mark 1/8 and 1/4 cycles/pixel.}
  \label{fig:embedding_visualization}
\end{figure*}

Fig.~\ref{fig:embedding_visualization} shows a representative example with the original image, its TF reconstruction, and the watermarked images and residuals from four methods. The residual maps exhibit different spatial patterns. For ISCMark, the residual pattern extends across the image. In this example, the DFT spectrum of the ISCMark residual shows bright regions near the center, while several peaks in the WaveGuard spectrum lie farther from the center. The DCT spectrum of the ISCMark residual also shows a concentration of energy at low frequencies.

\subsection{Image-Level Frequency Distributions}

Across the same 50 randomly selected images, the mean low-frequency energy share for ISCMark is higher than that of each of the three baselines, as shown in the left panel of Fig.~\ref{fig:embedding_frequency_supp}. The mean paired difference relative to SepMark is 14.26 percentage points (95\% CI: 13.08--15.47).

In Fig.~\ref{fig:embedding_frequency_supp}(b), the mean cumulative energy share is highest for ISCMark at each of the three selected cutoffs: 3/32, 1/8, and 5/32 cycles/pixel. Fig.~\ref{fig:frequency_analysis}\subref*{fig:isc_band_reconstruction} shows that reconstruction errors are lower in the low-frequency band. Together, these results suggest that watermark energy is concentrated in image components that are better preserved during ISC transmission.

\section{Supplementary Ablation and SGP Analysis}
\label{sec:supplementary_experiments}

\subsection{Supplementary Ablation Study}
\label{sec:equal_budget_ablation}

In Tab.~\ref{tab:objective_ablation}, we compare the models obtained after the three successive training stages. For the supplementary ablation in Tab.~\ref{tab:equal_budget_ablation}, we continue training each ablated model without changing its module configuration until it has received the same total number of optimization updates as the full model.

\begin{table}[t]
  \centering
  \caption{Supplementary ablation results with an image resolution of $256\times256$ pixels and a message length of 128 bits. PSNR is reported in dB. C1--C3 report the mean BER (\%) for the three evaluation conditions. Avg. is the mean across these conditions.}
  \label{tab:equal_budget_ablation}
  \fontsize{9}{10.2}\selectfont
  \setlength{\tabcolsep}{1.2pt}
  \renewcommand{\arraystretch}{1.08}
  \begin{tabular*}{\columnwidth}{@{\extracolsep{\fill}}lcccccc@{}}
    \toprule
    Configuration & PSNR$\uparrow$ & SSIM$\uparrow$ & C1$\downarrow$ & C2$\downarrow$ & C3$\downarrow$ & Avg.$\downarrow$ \\
    \midrule
    w/o ASR and FRC & 46.85 & 0.99 & 30.05 & 4.16 & 37.17 & 23.79 \\
    w/o FRC & 40.98 & 0.98 & 3.89 & 0.86 & 19.44 & 8.07 \\
    Full model & 40.05 & 0.98 & 4.15 & 0.98 & 14.44 & 6.52 \\
    \bottomrule
  \end{tabular*}
\end{table}

Among models without FRC, C1 BER decreases from 30.05\% without ASR to 3.89\% with ASR, indicating improved watermark recovery after ISC transmission. Among models with ASR, C3 BER decreases from 19.44\% without FRC to 14.44\% with FRC, indicating improved recovery after subsequent deepfake manipulation. With both components present, the average BER across C1--C3 is lowest at 6.52\%, and PSNR is 40.05 dB.

\subsection{Memory Usage and Gradient Consistency}
\label{sec:sgp_memory_gradient}

We evaluate the memory requirements and gradient consistency of SGP relative to Full. Full denotes retention of the computation graph at every reconstruction step. Following the training procedure, either LSR or OGR is randomly selected at each iteration. The image resolution is $256\times256$ pixels, the message length is 128 bits, and the watermark decoder is frozen. Peak allocated GPU memory is measured on the same NVIDIA A40 (48 GB) as in Tab.~\ref{tab:sgp_memory} and averaged over repeated runs.

At batch size 1, we compare gradients with respect to the watermark encoder parameters under SGP and Full. For each image, both use the same randomly selected reconstruction surrogate. For the ASR setting, gradients are computed from the ASR loss. For the ASR+FRC setting, gradients are computed from the weighted sum of the ASR and FRC losses, using the same weights as in training. Cosine similarity is computed for each image and averaged over 50 randomly selected images.

\begin{table}[t]
  \centering
  \caption{Peak allocated GPU memory and encoder gradient consistency with one reconstruction surrogate randomly selected at each iteration. The image resolution is $256\times256$ pixels. Cosine similarity is averaged over 50 randomly selected images at batch size 1.}
  \label{tab:sgp_memory_gradient}
  \fontsize{9}{10.2}\selectfont
  \setlength{\tabcolsep}{3pt}
  \begin{tabular*}{\columnwidth}{@{\extracolsep{\fill}}lcccc@{}}
    \toprule
    Setting & \shortstack{Batch\\size} & \shortstack{Full\\(GiB)} & \shortstack{SGP\\(GiB)} & \shortstack{Cosine\\similarity} \\
    \midrule
    ASR & 1 & 27.97 & 10.28 & 0.8674 \\
    ASR & 2 & OOM & 17.05 & -- \\
    ASR & 3 & OOM & 23.83 & -- \\
    ASR & 4 & OOM & 30.53 & -- \\
    ASR+FRC & 1 & 28.16 & 10.46 & 0.8661 \\
    ASR+FRC & 2 & OOM & 17.41 & -- \\
    ASR+FRC & 3 & OOM & 24.37 & -- \\
    ASR+FRC & 4 & OOM & 31.25 & -- \\
    \bottomrule
  \end{tabular*}
\end{table}

In Tab.~\ref{tab:sgp_memory_gradient}, the mean cosine similarity between the SGP and Full encoder gradients at batch size 1 is 0.8674 for ASR and 0.8661 for ASR+FRC. These values indicate high directional alignment. Peak allocated GPU memory for ASR decreases from 27.97 to 10.28 GiB under SGP with a similar reduction for ASR+FRC. At batch sizes of 2--4, the runs complete with SGP but encounter out-of-memory errors with Full.

\end{document}